\pdfoutput=1
\documentclass[10pt,twocolumn]{article}

\usepackage[T1]{fontenc}
\usepackage{lmodern}
\usepackage[margin=0.70in,columnsep=0.24in]{geometry}
\usepackage{amsmath,amssymb,amsfonts,amsthm,bm}
\usepackage{booktabs}
\usepackage{array}
\usepackage{multirow}
\usepackage{graphicx}
\usepackage{xcolor}
\usepackage{url}
\usepackage{tikz}
\usetikzlibrary{arrows.meta,positioning,shapes.geometric,fit,backgrounds}
\usepackage{caption}
\usepackage{titlesec}
\usepackage{microtype}
\usepackage[round,authoryear]{natbib}
\usepackage{hyperref}
\hypersetup{
  colorlinks=true,
  linkcolor=blue!60!black,
  citecolor=blue!60!black,
  urlcolor=blue!60!black,
  pdftitle={Fast Algebraic Uniform Design and Data-Driven Inverse-Response Double Sampling for Tetrapeptide and Pentapeptide Property Prediction},
  pdfauthor={Haojin Zhou and Jiaqi Wang}
}

\newtheorem{lemma}{Lemma}
\newtheorem{proposition}{Proposition}
\newtheorem{theorem}{Theorem}

\titleformat{\section}{\large\bfseries}{\thesection}{0.6em}{}
\titleformat{\subsection}{\normalsize\bfseries}{\thesubsection}{0.5em}{}
\titleformat{\subsubsection}{\normalsize\itshape}{\thesubsubsection}{0.5em}{}

\newcommand{\AP}{\mathrm{AP}}
\newcommand{\pI}{\mathrm{pI}}
\newcommand{\UD}{\mathrm{UD}}
\newcommand{\MD}{\mathrm{MD}_2}
\newcommand{\DD}{\mathrm{DD}}
\newcommand{\OA}{\mathrm{OA}}
\newcommand{\MSE}{\mathrm{MSE}}
\newcommand{\NMSE}{\mathrm{NMSE}}
\newcommand{\RMSE}{\mathrm{RMSE}}
\newcommand{\LOO}{\mathrm{LOO}}
\newcommand{\TV}{\mathrm{TV}}
\newcommand{\ARI}{\mathrm{ARI}}
\newcommand{\NMI}{\mathrm{NMI}}
\newcommand{\CH}{\mathrm{CH}}
\newcommand{\DB}{\mathrm{DB}}
\newcommand{\Sil}{\mathrm{Sil}}
\newcommand{\Cov}{\mathrm{Cov}}
\newcommand{\R}{\mathbb{R}}
\newcommand{\F}{\mathbb{F}}
\newcommand{\Z}{\mathbb{Z}}

\title{\vspace{-1.6em}\Large\bfseries Fast Algebraic Uniform Design and Data-Driven Inverse-Response Double Sampling for Tetrapeptide and Pentapeptide Property Prediction}

\author{
  \normalsize\bfseries Haojin Zhou$^{1,*}$ and Jiaqi Wang$^{2,*}$\\[0.35em]
  \footnotesize $^{1}$Guangzhou Women and Children Medical Center, Guangzhou, China\\[-0.12em]
  \footnotesize $^{2}$Department of Chemistry, State Key Laboratory of Synthetic Chemistry, The University of Hong Kong,\\[-0.15em]
  \footnotesize Pokfulam Road, Pokfulam, Hong Kong SAR 999077, China\\[0.15em]
  \footnotesize $^{*}$To whom correspondence should be addressed. E-mail: \texttt{haojin\_zhou@hotmail.com} (H.Z.); \texttt{benwang@hku.hk} (J.W.)\\[-0.12em]
  \footnotesize ORCID: \href{https://orcid.org/0000-0003-0802-099X}{https://orcid.org/0000-0003-0802-099X} (H.Z.); \href{https://orcid.org/0000-0002-5045-1497}{https://orcid.org/0000-0002-5045-1497} (J.W.)
}
\date{}

\begin{document}

\twocolumn[{
\begin{@twocolumnfalse}
\maketitle
\vspace{-2.2em}
\begin{abstract}
\small
\noindent\textbf{Motivation:}
Peptides hold broad promise in drug discovery and materials science, yet predicting their physicochemical properties across vast sequence libraries remains a grand challenge. Viewing all peptides collectively as a physicochemical space embedded in a topological geometric space, we aim to comprehend its global structure and best utilize otherwise isolated observations. Building on Uniform Experimental Design ($\UD$)--embedded machine learning \citep{Yan2025,Zhu2026}, we audit and refine the one-shot $\UD$ pipeline (\texttt{UD-AI-Peptide}), identifying three scaling bottlenecks: input-space $\UD$ under-represents rare response tails (e.g.\ $\AP > 2.3$ at $0.45\%$ of pentapeptides); \texttt{GenUD} scales as $O(n^2 s)$ and can emit duplicate sequences (up to $766$ at $n = 16{,}000$); and the reference Transformer has implementation issues that limit tail extrapolation.

\smallskip
\noindent\textbf{Results:}
(i) Sub-50\,ms, duplicate-free constructors (\texttt{Fast-Algebraic-OA}, \texttt{Fast-GGLP-CF}, \texttt{Fast-O(1)-DD-CE}) yield $5.5\times$ lower $\DD$ than \texttt{GenUD} at $s = 4$, $n = 16{,}000$, and construct exact Strength-3 $\OA(n, 5, 20, 3)$ designs at $s = 5$ in $<26$\,ms. (ii) We prove asymptotic weighted-$\MSE$ optimality of a $D_1$-inclusive warped-quantile $\hat{f}_1^{-1}(\UD)$ double-sampling design, which matches one-shot \texttt{GenUD\_3000} on tetrapeptide $\AP$ with $33\%$ fewer simulations, cuts $\pI$-cliff $\RMSE$ by $61$--$73\%$, and on $3.2\times 10^6$ pentapeptides lowers tail $\RMSE$ by $30.6\%$ ($n = 3{,}200$) and $41.4\%$ ($n = 4{,}800$). (iii) Power-law learning curves show that $0.99\%$ of tetrapeptides ($n^* = 1{,}590$) and $0.094\%$ of pentapeptides ($n^* = 3{,}021$) suffice for $\AP$ $\MSE \le 0.0049$ and $0.0040$, respectively. (iv) Full-universe clustering reveals an exploration--prediction duality: one-shot $\UD$ recovers cluster shares ($\ARI = 0.960$--$0.972$), whereas double sampling enriches extreme clusters ($1.4$--$2.25\times$).

\smallskip
\noindent\textbf{Availability and implementation:}
C++17/OpenMP constructors, benchmarks, and Python scripts are in the project \path{scripts/} directory (public repository/Zenodo DOI to be inserted on acceptance).

\smallskip
\noindent\textbf{Contact:} \href{mailto:haojin_zhou@hotmail.com}{haojin\_zhou@hotmail.com}; \href{mailto:benwang@hku.hk}{benwang@hku.hk}

\smallskip
\noindent\textbf{Keywords:} Peptide, Uniform Design, Double Sampling, Prediction, Transformer.
\end{abstract}
\vspace{0.6em}
\end{@twocolumnfalse}
}]

\section{Introduction}

Peptides hold significant promise in drug discovery and materials science owing to their biocompatibility, multifunctionality, chemical tunability, ease of synthesis, and ability to self-assemble into ordered nanostructures such as hydrogels, nanofibers, nanotubes, and nanoparticles \citep{Frederix2015}. These functional assemblies have enabled advances in targeted drug delivery, tissue-engineering scaffolds, noninvasive bioimaging, catalysis, and antimicrobial therapeutics against drug-resistant pathogens. However, accurately predicting sequence-dependent physicochemical properties---a prerequisite for application development, including aggregation propensity ($\AP$), water--octanol hydrophilicity ($\log P$), and isoelectric point ($\pI$)---remains a grand challenge due to the sheer quantity of possible peptides and the computationally or experimentally expensive processes required to obtain accurate property values. Because every residue position can be occupied by any of the $20$ canonical amino acids, the combinatorial sequence space expands exponentially with chain length, from $160{,}000$ tetrapeptides and $3.2$ million pentapeptides to $1.28$ billion heptapeptides and $25.6$ billion octapeptides, rendering exhaustive experimental screening or molecular simulation impossible beyond the shortest chains.

Rather than studying individual peptides in isolation, this project starts from the perspective that all peptides collectively constitute a physicochemical space that can be embedded in a topological geometric space. Our overarching goal is to comprehend the global structure of this space and make the best use of existing simulation and experimental results, which are ordinarily isolated from one another. As a first step toward this vision, the present study initiates a \emph{de novo} experimental design on the complete spaces of tetrapeptides ($20^4 = 160{,}000$) and pentapeptides ($20^5 = 3.2\times 10^6$), and systematically evaluates how many peptides---and what proportion of the entire sequence space---suffice to accurately predict all tetrapeptides and pentapeptides, respectively.

In recent years, coupling physics-based molecular simulations with artificial intelligence (AI) has emerged as a powerful paradigm for navigating vast peptide landscapes. Coarse-grained molecular dynamics (CGMD) simulations using the Martini force field \citep{Marrink2007,Frederix2015} generate consistent, high-throughput estimates of self-assembly propensity, while classical machine-learning algorithms (random forests, support vector machines, and gradient-boosted trees), sequence-based deep neural networks (such as Transformers), and generative or active-learning frameworks use these simulation datasets to predict properties across orders-of-magnitude larger peptide libraries. Despite rapid progress in neural architectures and molecular descriptors, the accuracy and generalizability of any AI surrogate ultimately depend on the quality, diversity, and representativeness of its training set.

Recent studies have highlighted that training-set sampling strategy is an overlooked yet decisive determinant of predictive accuracy for peptide physicochemical properties. \citet{Yan2025} systematically compared four sampling frameworks across $22$ dataset budgets for Transformer-based prediction of tetrapeptide $\AP$, $\log P$, and $\pI$, demonstrating that deliberate space-filling selection substantially outperforms naive random sampling. Building on this foundation, \citet{Zhu2026} established a Uniform Experimental Design \citep[$\UD$;][]{Fang1980,FangWang1994}--embedded AI framework across all $160{,}000$ tetrapeptides, showing both theoretically and empirically that maintaining a balanced $5\%$ occupation frequency for every amino acid at every position yields unbiased, highly dissimilar training subsets that compel AI models to learn underlying physicochemical principles rather than memorizing local variants. At the same time, \citet{Zhu2026} noted that one-shot input-space $\UD$ assumes no prior knowledge of the property landscape and identified adaptive, two-stage sequential design as an important next step.

Extending $\UD$-embedded peptide discovery from tetrapeptides to the $3.2$-million pentapeptide universe exposes three practical bottlenecks that motivate the present study:
\begin{enumerate}
  \item \textbf{Under-representation of rare, functionally valuable regimes:} Uniform coverage of amino-acid sequences does not produce uniform coverage of physical properties. Nearly half of all tetrapeptides and pentapeptides cluster in ordinary intermediate aggregation ranges, whereas strong self-assembling candidates ($\AP > 2.3$, just $0.45\%$ of pentapeptides) and narrow pH-transition cliffs ($\pI \in [4.0, 4.5]$, $0.096\%$ of tetrapeptides) are severely under-sampled by one-shot designs, causing elevated tail prediction errors precisely where peptide engineers search for new hydrogels and responsive biomaterials.
  \item \textbf{Computational scaling and duplicate collisions:} Conventional iterative $\UD$ software (\texttt{UniDOE::GenUD} in R) becomes slow at large sample sizes, struggles to scale to pentapeptides and longer chains, relies on an alphabetical ordering of amino acids rather than a permutation-invariant categorical metric, and can emit duplicate peptide sequences that waste simulation budget.
  \item \textbf{Actionable design guidelines for experimentalists:} Before launching expensive CGMD or wet-lab campaigns on larger libraries, practitioners need clear answers to two operational questions: how many peptides (and what proportion of the whole space) actually suffice to hit a target prediction error, and how different sampling designs capture the topological and biophysical cluster structure of the peptide space.
\end{enumerate}

\begin{figure*}[tp]
\centering
\resizebox{!}{0.79\textheight}{%
\begin{tikzpicture}[
  pill/.style={rectangle, rounded corners=13pt, draw=emerald!65!black, fill=green!7!white, line width=1.0pt, text width=12.6cm, align=flush center, font=\small\bfseries, inner sep=6pt, minimum height=0.88cm},
  proc/.style={rectangle, rounded corners=4pt, draw=blue!55!black, fill=blue!5!white, line width=0.9pt, text width=11.6cm, align=flush center, font=\small, inner sep=6pt, minimum height=0.98cm},
  subproc/.style={rectangle, rounded corners=4pt, draw=teal!65!black, fill=teal!6!white, line width=0.9pt, text width=5.45cm, align=flush center, font=\small, inner sep=6pt, minimum height=1.28cm},
  dec/.style={diamond, aspect=3.6, draw=orange!75!black, fill=orange!11!white, line width=0.95pt, align=flush center, font=\small\bfseries, inner sep=2.2pt},
  arr/.style={-{Stealth[length=2.5mm,width=1.8mm]}, line width=1.0pt, draw=black!84},
  lbl/.style={font=\footnotesize\bfseries, fill=white, inner sep=2pt},
  phase/.style={font=\footnotesize\bfseries, fill=white, inner sep=2.5pt, anchor=west}
]
\definecolor{emerald}{rgb}{0.05,0.52,0.34}
\definecolor{indigo}{rgb}{0.22,0.22,0.58}

\node[pill] (start) {START: Combinatorial Peptide Space $\mathcal{X} = \{0,\dots,19\}^s$ ($s \in \{4,5\}$), Total Budget $n = n_1 + n_2$};

\node[proc, below=0.82cm of start] (p1a) {\textbf{Stage 1 --- Collision-Free Input Exploration ($D_1$, $n_1$ runs)}\\
Generate exact U-type $\UD$ ($5\%$ per amino acid per position, $0$ duplicates) via\\
\texttt{Fast-Algebraic-OA} or \texttt{Fast-O(1)-DD-CE} ($<50$\,ms)};

\node[proc, below=0.42cm of p1a] (p1b) {\textbf{Property Evaluation \& Stage-1 Surrogate Screening}\\
Observe true responses $y(D_1)$ (CGMD $\AP$, $\log P$, $\pI$); fit deterministic \texttt{KRRModel} $\hat{f}_1$;\\
score candidate pool $\mathcal{X}_{\mathrm{pool}}$ and compute analytical LOOCV residuals $e_i^{\LOO}$};

\coordinate[below=0.95cm of p1b] (split1);
\coordinate[below=0.35cm of split1] (p2mid);
\node[subproc, anchor=north] (p2l) at ([xshift=-3.10cm]p2mid) {\textbf{Local Response Distortion $d(x)$}\\
Combine Hamming-1 mutational\\
gradient $g(x)$ ($19s$ single mutants)\\
+ smoothed LOOCV residual $\hat{r}_1(x)$};

\node[subproc, anchor=north] (p2r) at ([xshift=3.10cm]p2mid) {\textbf{Equal-Mass Quantile Fibers $Q_1,\dots,Q_B$}\\
Partition $\mathcal{X}_{\mathrm{pool}}$ into $B = 50$ equal-size\\
fibers by $\hat{f}_1$; compute Winsorized\\
span $\Delta\hat{y}_b$ and weight $W_b(\alpha,\beta)$};

\coordinate[below=0.38cm of p2l.south -| split1] (join1);
\node[proc, below=0.68cm of join1] (p3a) {\textbf{Stage 2 --- $D_1$-Inclusive Water-Filling Quota Allocation}\\
Retain $100\%$ of $D_1$ ($c_b^{(1)} = |D_1 \cap Q_b|$); solve unique water level $\tau > 0$\\
so Stage-2 quotas $m_b(\tau) = \min(|Q_b\setminus D_1|,\, [\tau\widetilde{W}_b - c_b^{(1)}]_+)$ sum to $n_2$};

\node[proc, below=0.42cm of p3a] (p3b) {\textbf{Cross-Fiber Space-Filling Selection ($D_2$, $n_2$ runs) \& Model Retraining}\\
Round-robin selection minimizing RKHS repulsion + $O(1)$ $\DD$ potential $-$ distortion bonus;\\
evaluate $y(D_2)$, form $D = D_1 \cup D_2$, and retrain surrogate $\hat{f}$};

\node[dec, below=0.72cm of p3b] (dec1) {Additional sequential stage ($|D| < n_{\mathrm{target}}$)?};
\node[pill, below=0.68cm of dec1] (stop) {END: Final Surrogate $\hat{f}$ on $D = D_1 \cup D_2$, $\MSE$ Sufficiency Laws, and Cluster Evaluation};

\begin{pgfonlayer}{background}
  \node[fit=(p1a)(p1b), draw=blue!50!black, dashed, line width=0.8pt, rounded corners=6pt, fill=blue!2!white, inner xsep=11pt, inner ysep=13pt] (f1) {};
  \node[phase, text=blue!55!black] at ([xshift=10pt]f1.north west) {Phase 1: Stage-1 Uniform Exploration};

  \node[fit=(p2l)(p2r), draw=teal!55!black, dashed, line width=0.8pt, rounded corners=6pt, fill=teal!2!white, inner xsep=11pt, inner ysep=13pt] (f2) {};
  \node[phase, text=teal!60!black] at ([xshift=10pt]f2.north west) {Phase 2: Quantile Warping};

  \node[fit=(p3a)(p3b), draw=indigo!60!black, dashed, line width=0.8pt, rounded corners=6pt, fill=blue!1.5!white, inner xsep=11pt, inner ysep=13pt] (f3) {};
  \node[phase, text=indigo!75!black] at ([xshift=10pt]f3.north west) {Phase 3: Stage-2 Selection};
\end{pgfonlayer}

\draw[arr] (start.south) -- (p1a.north);
\draw[arr] (p1a.south) -- (p1b.north);
\draw[line width=1.0pt, draw=black!84] (p1b.south) -- (split1);
\draw[arr] (split1) -| (p2l.north);
\draw[arr] (split1) -| (p2r.north);
\draw[line width=1.0pt, draw=black!84] (p2l.south) |- (join1);
\draw[line width=1.0pt, draw=black!84] (p2r.south) |- (join1);
\draw[arr] (join1) -- (p3a.north);
\draw[arr] (p3a.south) -- (p3b.north);
\draw[arr] (p3b.south) -- (dec1.north);
\draw[arr] (dec1.south) -- node[lbl, right=4pt] {No (Budget complete)} (stop.north);

\coordinate (rchan) at ([xshift=1.15cm]f1.east);
\draw[arr] (dec1.east) -- (rchan |- dec1.east) -- (rchan |- p1b.east) node[lbl, pos=0.50, rotate=90, above=3pt] {Yes (Multi-stage $K \ge 3$: set $D_1 \leftarrow D$, refit $\hat{f}_k$)} -- (p1b.east);
\end{tikzpicture}%
}
\caption{End-to-end workflow of the proposed fast collision-free $\UD$ and $D_1$-inclusive Warped-Quantile $\hat{f}_1^{-1}(\UD)$ double-sampling framework, structured as a multi-phase algorithmic flowchart analogous to the SOAT architecture of \citet{Zhu2026}. Dashed panels delineate Stage-1 uniform exploration, inverse-response quantile warping with local distortion, and Stage-2 water-filling augmentation with optional multi-stage ($K \ge 3$) feedback.}
\label{fig:workflow}
\end{figure*}
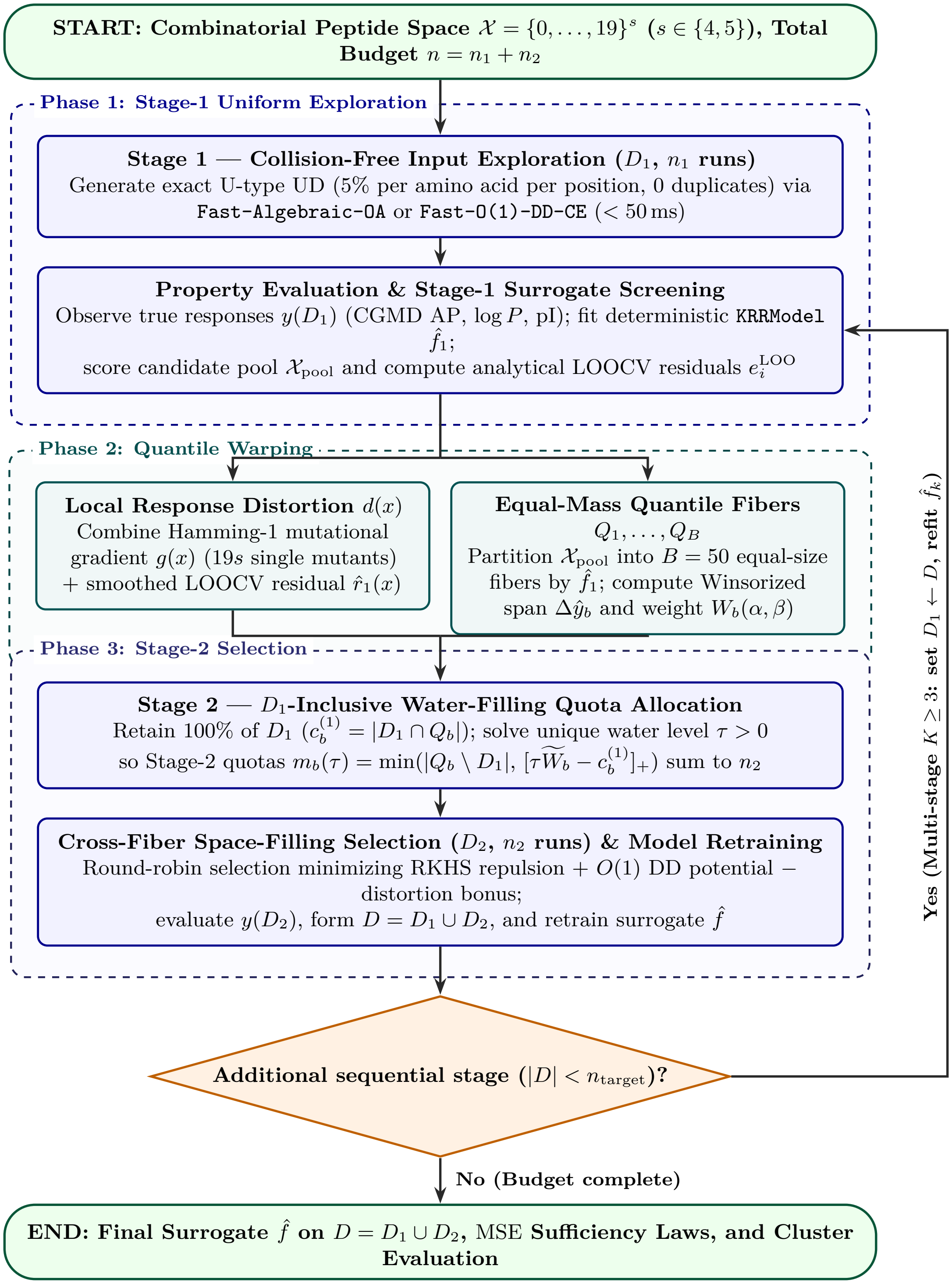

The significance of this article lies in bridging statistical experimental design theory with a geometric, space-level view of large-scale peptide discovery (Figure~\ref{fig:workflow}). First, we introduce sub-50\,ms, duplicate-free uniform design generators that scale cleanly across tetrapeptides and pentapeptides while eliminating 3-way projection aliasing. Second, we establish a formal mathematical framework and optimality theorem for a Stage-1--preserving (``$D_1$-inclusive'') inverse-response double-sampling strategy that retains and leverages every prior observation while focusing Stage-2 budget on rare functional tails and steep property-transition boundaries. Third, across the complete $160{,}000$-tetrapeptide and $3.2$-million pentapeptide libraries, we determine exact sample-size and whole-space proportion sufficiency laws and map how every sampling strategy represents the full-universe biophysical cluster structure, laying the methodological foundation for future extensions to longer oligopeptides.

\section{Materials and methods}

\subsection{Fast collision-free Stage-1 UD constructors for \texorpdfstring{$s = 4$ and $s = 5$}{s = 4 and s = 5} peptide libraries}

Evaluating Mixture Discrepancy ($\MD^2$) from scratch scales as $O(n^2 s)$ ($O(n s)$ per swap), making R-based \texttt{UniDOE::GenUD} prohibitively slow at large $n$ and $s \ge 5$. Literature on fast $\UD$ construction spans four families: (1) number-theoretic Good Lattice Points (GLP), Cutting Methods, Generalized GLP with level permutations, FFT Component-by-Component rank-1 lattices ($O(s n \log n)$), and linear-code $\UD$s \citep{Korobov1959,Fang1980,HuaWang1981,FangWang1994,MaFang2004,Nuyens2006,ZhouXu2015,ElsawahFang2021,Qi2023,Vazquez2024,Lai2024}; (2) deterministic doubling, tripling, and quadrupling expansions ($O(n s)$) \citep[reviewed in \citealp{Celem2026}]{LiQin2020,Elsawah2021,Elsawah2022,Elsawah2024,ElsawahLaala2026}; (3) C++ incremental coordinate-exchange and augmented $\UD$s (\texttt{ESE}, Adjusted TA, \texttt{PyUniDOE}/\texttt{AugUD}) \citep{Jin2005,FangKe2017,Yang2017,YangZhang2021}; and (4) non-uniform and output space-filling designs (\texttt{MED}, Support Points, \texttt{IRSF}, \texttt{OSFD-EI}) \citep{Joseph2015,MakJoseph2018,Lu2021,Wang2024,Elsawah2026}.

We implement three sub-50\,ms, collision-free C++17 constructors (each optionally polished by a $2$\,ms $20$-level permutation pass):

\subsubsection{Fast-Algebraic-OA (\texorpdfstring{$\F_4\times\Z_5$}{F4 x Z5} Strength-2 cosets and \texorpdfstring{$[5,3,3]$}{[5,3,3]} MDS Strength-3 linear codes)}
Since $q = 20 = 4 \times 5$, the finite ring $R = \F_4 \times \Z_5$ admits three unit multipliers $\lambda_1 = (1,1)$, $\lambda_2 = (\omega,2)$, $\lambda_3 = (\omega^2,3)$ whose pairwise differences $\lambda_2 - \lambda_1 = (\omega^2,1)$, $\lambda_3 - \lambda_1 = (\omega,2)$, and $\lambda_3 - \lambda_2 = (1,1)$ are all units in $R$. Hence, for every shift $(\Delta_1,\dots,\Delta_{s-2}) \in R^{s-2}$ ($s\in\{4,5\}$),
\begin{equation}
\begin{aligned}
\psi_{\Delta}(u,v) = \big(&u,\; v,\; u + \lambda_1 v + \Delta_1,\; \dots, \\
&u + \lambda_{s-2}v + \Delta_{s-2}\big)
\end{aligned}
\label{eq:oa2}
\end{equation}
forms an \emph{exact Strength-2 Orthogonal Array} $\OA(400, s, 20, 2)$ partitioning $\mathcal{X}$ into $20^{s-2}$ pairwise-disjoint, collision-free blocks. Crucially, for $s = 5$ we traverse coset shifts $(\Delta_1,\Delta_2,\Delta_3) \in R^3$ via pairwise-coprime strides $(7, 11, 13)$ rather than a linear subspace, eliminating 3-way projection aliasing (which otherwise inflates $\mathrm{Max3D}$ from $1.50$ to $9.50$ at $n = 4{,}000$). For larger run sizes ($n \in \{8{,}000, 16{,}000, 32{,}000\}$): (i) at $s = 4$, $\Z_{20}$ parity cosets $u_0 + u_1 + u_2 + u_3 \equiv c \pmod{20}$ ($c\in\{0\}$ or $\{0,10\}$) yield exact Strength-3 $\OA(8{,}000, 4, 20, 3)$ and $\OA(16{,}000, 4, 20, 3)$; and (ii) at $s = 5$, the direct product of $[5,3,3]$ Maximum Distance Separable (MDS) codes over $\F_4$ and $\F_5$,
\[
\setlength{\arraycolsep}{2.2pt}
G_4 = \begin{pmatrix} 1&0&0&1&1\\0&1&0&1&\omega\\0&0&1&1&\omega^2\end{pmatrix},\;\;
G_5 = \begin{pmatrix} 1&0&0&1&1\\0&1&0&1&2\\0&0&1&1&4\end{pmatrix},
\]
has every $\binom{5}{3} = 10$ $3\times 3$ submatrix invertible over both $\F_4$ and $\F_5$, generating exact Strength-3 $\OA(8{,}000 m, 5, 20, 3)$ ($m\in\{1,2,4\}$) in $\approx 20$\,ms with $0$ duplicates and $0.00$ 1D, 2D, and 3D projection deviations.

\subsubsection{Fast-GGLP-CF}
Screens coprime Korobov generators $h = (1, a, \dots, a^{s-1}) \bmod n$ by 2D projection variance, eliminates quantization collisions via U-type-preserving 2-row swaps against an $O(1)$ bitset, and polishes $20$-level permutations.

\subsubsection{Fast-O(1)-DD-CE (exact \texorpdfstring{$O(1)$}{O(1)}-per-swap categorical Discrete Discrepancy)}
For unordered amino acids, Discrete Discrepancy \citep{Hickernell2002,QinFang2004} with $a = 1.5, b = 1.0$ removes alphabetical bias:
\begin{equation}
\begin{aligned}
(\DD(P))^2 &= -\left(\frac{a + (q - 1)b}{q}\right)^s \\
&\quad + \frac{1}{n^2}\sum_{i=1}^n\sum_{k=1}^n a^{\delta(u_i,u_k)}\, b^{s-\delta(u_i,u_k)},
\end{aligned}
\label{eq:dddef}
\end{equation}
where $\delta(u_i,u_k) = \sum_{j=1}^s \mathbf{1}\{u_{ij} = u_{kj}\}$. Expanding $(1.5)^m = (1 + 0.5)^m = \sum_{r=0}^s 0.5^r \binom{m}{r}$ expresses $\sum_{k\in D\setminus\{u\}} (1.5)^{\delta(u,u_k)}$ \emph{identically} via marginal coincidence tensors $C_J(u_J)$ ($1\le |J|\le s-1$):
\begin{equation}
\sum_{k\in D\setminus\{u\}} (1.5)^{\delta(u,u_k)} = |D| + \sum_{r=1}^{s-1} 0.5^r \sum_{|J|=r} C_J(u_J).
\label{eq:o1dd}
\end{equation}
Total memory is only $130$\,KB for $s = 4$ (L2 cache) and $3.5$\,MB for $s = 5$ (L3 cache), completing $30{,}000$--$40{,}000$ exact $O(1)$-per-swap coordinate-exchange moves in $24$--$47$\,ms even at $n = 32{,}000$ (and extending directly to longer oligopeptides $s \ge 7$ via 2D/3D marginal truncation; Section~5).

\subsection{A mathematical framework and optimality of \texorpdfstring{$D_1$}{D1}-inclusive inverse-response double sampling}

Following the mathematical formulation introduced for one-shot $\UD$ in \citet{Zhu2026} (Section~2.1), we formalize the sequential double-sampling problem on discrete peptide spaces and prove the asymptotic $\MSE$ optimality of our $D_1$-inclusive warped-quantile $\hat{f}_1^{-1}(\UD)$ design.

Consider evaluating an $s$-peptide sequence $x = (x_1, \dots, x_s) \in \mathcal{X} = \{0, 1, \dots, q-1\}^s$ ($q = 20$ canonical amino acids, total cardinality $N = 20^s$) for a physicochemical property $y \in \mathcal{Y} \subset \R$ governed by the statistical model
\begin{equation}
y(x) = f(x) + \epsilon(x), \qquad \mathbb{E}[\epsilon(x)] = 0,\quad \mathrm{Var}(\epsilon(x)) = \sigma^2,
\label{eq:model}
\end{equation}
where $f:\mathcal{X}\to\R$ is the true sequence--property mapping and $\epsilon$ captures simulation or measurement noise (e.g., finite-trajectory CGMD variance). Because exhaustive evaluation of $N = 20^s$ sequences is intractable for $s \ge 4$ ($160{,}000$ tetrapeptides, $3.2\times 10^6$ pentapeptides, $1.28\times 10^9$ heptapeptides, $2.56\times 10^{10}$ octapeptides), we seek a design $D \subset \mathcal{X}$ of total budget $|D| = n$ and estimator $\hat{f}(\cdot \mid D, y(D))$ addressing four coupled questions:
\begin{enumerate}
  \item Given an initial Stage-1 sample $D_1$ ($|D_1| = n_1$) and observed responses $y(D_1)$, how should an additional $n_2$ runs ($n = n_1 + n_2$) be allocated once $y(D_1)$ reveals non-uniform response density $p_Y(y)$ and spatially heterogeneous local variation?
  \item How can $100\%$ of Stage-1 observations $D_1$ be retained inside $D = D_1 \cup D_2$ without wasting prior simulations or inducing discrete preimage clustering?
  \item What minimum sample size $n^*$ (or whole-space fraction $p^* = n^*/20^s$) suffices to achieve a prescribed global or tail $\MSE$ target?
  \item How does response-adaptive sampling trade off supervised prediction accuracy against unsupervised representation of full-space biophysical clusters?
\end{enumerate}

For a completely unknown $f$, \citet{Zhu2026} established (Lemma~1 and Theorem~1) that an input-space $\UD$ minimizes asymptotic expected $\MSE$. We first record the discrete categorical counterpart for our Stage-1 collision-free constructors:

\begin{lemma}[Discrete uniformity and balance of collision-free Stage-1 $\UD$]
\label{lem:stage1}
Let $\mathcal{X} = \{0,\dots,q-1\}^s$ with uniform measure $\mu_0(x) = q^{-s}$. A collision-free Stage-1 design $D_1 \subset \mathcal{X}$ of size $n_1$ constructed by \texttt{Fast-Algebraic-OA} (Strength~$t \in \{2,3\}$) or \texttt{Fast-O(1)-DD-CE} satisfies exact 1D marginal balance ($|\{x\in D_1 : x_j = a\}| = n_1/q$ for every position $j$ and amino acid $a$), zero duplicates ($|D_1| = n_1$), and empirical discrepancy $\DD(D_1) \to 0$ as $n_1$ grows, so its empirical measure converges weakly to $\mu_0$.
\end{lemma}

Once Stage-1 responses $y(D_1)$ are observed, however, $f$ is no longer completely unknown: the Stage-1 surrogate $\hat{f}_1$ reveals both the pushforward response density $\hat{p}_Y(y)$ and the local difficulty landscape. On the discrete Hamming-1 sequence graph $\mathcal{N}_1(x) = \{x' \in \mathcal{X} : d_H(x,x') = 1\}$ ($|\mathcal{N}_1(x)| = 19s$), we quantify local difficulty via the \emph{local response distortion field} $d(x)$ combining the discrete mutational gradient $g(x)$ and kernel-smoothed analytical LOOCV residual $\hat{r}_1(x)$:
\begin{align}
g(x) &= \left(\frac{1}{19s}\sum_{x'\in\mathcal{N}_1(x)} \big(\hat{f}_1(x') - \hat{f}_1(x)\big)^2\right)^{1/2}, \label{eq:grad} \\
\hat{r}_1(x) &= \frac{\sum_{x_i\in D_1} K(x, x_i)\,|e_i^{\LOO}|}{\sum_{x_i\in D_1} K(x, x_i) + \varepsilon}, \label{eq:rloo} \\
d(x) &= \frac{1}{2}\,\frac{g(x)}{\bar{g}} + \frac{1}{2}\,\frac{\hat{r}_1(x)}{\bar{r}}, \label{eq:dist}
\end{align}
where $e_i^{\LOO} = \alpha_i / [(K_{D_1 D_1} + \lambda I)^{-1}]_{ii}$ for $(K_{D_1 D_1} + \lambda I)\alpha = y(D_1) - \bar{y}$ is evaluated analytically from the Stage-1 Cholesky factor without refitting.

Because $f:\mathcal{X}\to\R$ is many-to-one ($20^s \to 1\mathrm{D}$), equal-width response binning creates \emph{micro-fibers} of $5$--$20$ Hamming-1 mutants in extreme tails, inducing severe sequence clustering (\emph{preimage micro-fiber collapse}). Instead, we partition the non-test candidate pool $\mathcal{X}_{\mathrm{pool}}$ into $B = 50$ \emph{equal-cardinality quantile fibers} $Q_1, \dots, Q_B$ ordered by $\hat{f}_1(x)$ (substituting exact $y_i$ on $D_1$), with Winsorized interior response span $\Delta\hat{y}_b = \hat{y}_{(b,0.9)} - \hat{y}_{(b,0.1)}$, median span $\tilde{\Delta} = \mathrm{med}(\Delta\hat{y})$, and mean distortion $\bar{d}_b = |Q_b|^{-1}\sum_{x\in Q_b} d(x)$. Define the regularized Warped Uniformity--Distortion fiber weight
\begin{equation}
W_b(\alpha, \beta) = \min\!\big(\Delta\hat{y}_b,\; \kappa\tilde{\Delta}\big)^{\alpha}\cdot (\bar{d}_b)^{\,\beta},
\label{eq:warped}
\end{equation}
with $\alpha \in [0, 1]$, $\beta \ge 0$, $\kappa = 3.5$, and normalized weights $\widetilde{W}_b(\alpha,\beta) = W_b(\alpha,\beta) / \sum_{r=1}^B W_r(\alpha,\beta)$. Counting Stage-1 occupancy $c_b^{(1)} = |D_1 \cap Q_b|$ and setting $[z]_+ = \max(0,z)$, we determine the unique water level $\tau > 0$ such that the Stage-2 shortfall quotas
\begin{equation}
m_b(\tau) = \min\!\Big(|Q_b \setminus D_1|,\; \big[\tau\,\widetilde{W}_b(\alpha,\beta) - c_b^{(1)}\big]_+\Big)
\label{eq:waterfill}
\end{equation}
satisfy $\sum_{b=1}^B m_b(\tau) = n_2$ (with largest-remainder rounding).

\begin{proposition}[Discrete Radon--Nikodym Jacobian and water-filling projection]
\label{prop:waterfill}
Because each quantile fiber has constant cardinality $|Q_b| \approx |\mathcal{X}_{\mathrm{pool}}|/B$, its pushforward response density satisfies $\hat{p}_Y(y_b) \approx B^{-1}/\Delta\hat{y}_b$, so $\Delta\hat{y}_b \propto 1/\hat{p}_Y(y_b)$ is the exact discrete Radon--Nikodym Jacobian of $\hat{f}_1^{-1}$ while maintaining uniform fiber pool size $|Q_b|$ (preventing micro-fiber collapse). Moreover, for any target fiber distribution $\widetilde{W} = (\widetilde{W}_1,\dots,\widetilde{W}_B)$ and fixed Stage-1 counts $c_b^{(1)}$, the water-filling quota vector $m(\tau)$ in (\ref{eq:waterfill}) is the unique global minimizer of the constrained reverse-KL divergence $\sum_{b=1}^B \widetilde{W}_b \log\!\big(\widetilde{W}_b / ((c_b^{(1)} + m_b)/n)\big)$ subject to $0 \le m_b \le |Q_b\setminus D_1|$ and $\sum_{b=1}^B m_b = n_2$.
\end{proposition}

We now state the main optimality theorem justifying $D_1$-inclusive warped-quantile inverse-response double sampling over one-shot input-space $\UD$:

\begin{theorem}[Asymptotic $\MSE$ optimality of $D_1$-inclusive warped-quantile inverse-response double sampling]
\label{thm:optimality}
Let $\hat{f}(\cdot \mid D)$ be a consistent nonparametric or kernel ridge estimator trained on $n = n_1 + n_2$ distinct observations under (\ref{eq:model}) in the large-universe regime $1 \ll B \ll n_1 < n \ll 20^s$ (before fiber capacities $|Q_b\setminus D_1|$ saturate). Suppose that under a local/block-dominated kernel approximation, the conditional excess estimation risk on quantile fiber $Q_b$ ($b = 1,\dots,B$) above any irreducible observation/simulation noise floor $\MSE_\infty$ (cf.\ Eq.~\ref{eq:mselaw}) obeys the asymptotic power-law scaling
\begin{equation}
\mathbb{E}\!\left[\big(\hat{f}(x \mid D) - f(x)\big)^2 \,\middle|\, x \in Q_b\right] = C\,\frac{\bar{\eta}_b^2}{n_b^{\gamma}} + o(n_b^{-\gamma}),
\label{eq:fiber_risk}
\end{equation}
where $n_b = |D \cap Q_b| = c_b^{(1)} + m_b$, $C > 0$, $\gamma > 0$ is the effective convergence exponent, and $\bar{\eta}_b^2 > 0$ captures local signal difficulty (mutational roughness plus noise variance) on $Q_b$. For any positive priority weights $\omega = (\omega_1, \dots, \omega_B)$ ($\sum_b \omega_b = 1$, where $\omega_b = 1/B$ gives global excess $\MSE$ and $\omega_b \propto \Delta y_b$ gives response-range uniform excess $\MSE$), define the weighted integrated excess risk $\MSE_{\omega}(D) = \sum_{b=1}^B \omega_b\,\mathbb{E}[(\hat{f}(x\mid D) - f(x))^2 \mid x\in Q_b]$. Then:
\begin{enumerate}
  \item \textbf{Unique water-filling optimum:} Among all $D_1$-inclusive allocations ($n_b \ge c_b^{(1)}$, $\sum_b n_b = n$, neglecting fiber-capacity saturation), the unique asymptotic minimizer of $\MSE_{\omega}(D)$ is the water-filling design
  \begin{equation}
  \begin{aligned}
  n_b^* &= \max\!\big(c_b^{(1)},\; \tau\,\widetilde{W}_b^*\big),\\
  \widetilde{W}_b^* &= \frac{(\omega_b\,\bar{\eta}_b^2)^{1/(1+\gamma)}}{\sum_{r=1}^B (\omega_r\,\bar{\eta}_r^2)^{1/(1+\gamma)}},
  \end{aligned}
  \label{eq:opt_alloc}
  \end{equation}
  where $\tau > 0$ enforces $\sum_{b=1}^B n_b^* = n$.
  \item \textbf{Strict superiority over one-shot input $\UD$:} Whenever $n_1/n \le \min_b (B\,\widetilde{W}_b^*)$ (so no fiber is over-filled by $D_1$) and the difficulty-weighted profile $\{\omega_b \bar{\eta}_b^2\}_{b=1}^B$ is non-constant, $D^*$ strictly outperforms one-shot input-space $\UD$ ($n_b = n/B$) asymptotically with exact efficiency ratio
  \begin{equation}
  \lim_{n\to\infty}\frac{\MSE_{\omega}(D^*)}{\MSE_{\omega}(D_{\UD})} = \frac{\Big(\frac{1}{B}\sum_{b=1}^B (\omega_b \bar{\eta}_b^2)^{\frac{1}{1+\gamma}}\Big)^{1+\gamma}}{\frac{1}{B}\sum_{b=1}^B \omega_b \bar{\eta}_b^2} < 1,
  \label{eq:eff_ratio}
  \end{equation}
  with equality if and only if $\omega_b \bar{\eta}_b^2$ is constant across all fibers \citep[recovering Theorem~1 of][as the uniform special case $\alpha = \beta = 0$]{Zhu2026}.
  \item \textbf{Two-stage plugin consistency and inverse-transformation connection:} Along any sequence with $1 \ll B \ll n_1 < n \ll 20^s$, $n_1/n \to \rho \in (0, 1)$, and consistent Stage-1 surrogate $\hat{f}_1$ on $D_1$, the empirical spans $\Delta\hat{y}_b$ and distortion scores $\bar{d}_b$ converge in probability to their population values, so the empirical $D_1$-inclusive warped-quantile design $D = D_1 \cup D_2$ achieves the optimal asymptotic efficiency ratio (\ref{eq:eff_ratio}) while retaining $100\%$ of Stage-1 simulations.
\end{enumerate}
\end{theorem}

Setting $\omega_b \propto (\Delta y_b)^{\alpha(1+\gamma)}$ and $\bar{\eta}_b^2 \propto \bar{d}_b^{\,\beta(1+\gamma)}$ in (\ref{eq:opt_alloc}) directly recovers our operational fiber weighting (\ref{eq:warped}): $(\alpha,\beta) = (0,0)$ gives stratified uniform augmentation, $(1,0)$ yields discrete inverse-response $\hat{f}_1^{-1}(\UD)$ matching the inverse-transformation corollary of \citet{Zhu2026}, and intermediate $(\alpha,\beta) = (0.65, 0.70)$ balances global and tail $\MSE$ under noisy CGMD responses. A complete proof of Proposition~\ref{prop:waterfill} and Theorem~\ref{thm:optimality} via Karush--Kuhn--Tucker (KKT) conditions and Hölder's/Jensen's inequality is provided in Supplementary Note~S1.

\begin{figure*}[tp]
\centering
\resizebox{!}{0.81\textheight}{%
\begin{tikzpicture}[
  pill/.style={rectangle, rounded corners=13pt, draw=emerald!65!black, fill=green!7!white, line width=1.0pt, text width=12.6cm, align=flush center, font=\small\bfseries, inner sep=5.5pt, minimum height=0.82cm},
  algstep/.style={rectangle, rounded corners=3.5pt, draw=blue!55!black, fill=blue!5!white, line width=0.9pt, text width=11.4cm, align=flush center, font=\small, inner sep=5.5pt, minimum height=0.82cm},
  algsub/.style={rectangle, rounded corners=3.5pt, draw=teal!65!black, fill=teal!6!white, line width=0.9pt, text width=2.85cm, align=flush center, font=\small\bfseries, inner sep=4.5pt, minimum height=0.68cm},
  dec/.style={diamond, aspect=3.1, draw=orange!75!black, fill=orange!11!white, line width=0.95pt, align=flush center, font=\small\bfseries, inner sep=2pt},
  arr/.style={-{Stealth[length=2.4mm,width=1.7mm]}, line width=1.0pt, draw=black!84},
  lbl/.style={font=\footnotesize\bfseries, fill=white, inner sep=1.8pt},
  phase/.style={font=\footnotesize\bfseries, fill=white, inner sep=2.5pt, anchor=west}
]
\definecolor{emerald}{rgb}{0.05,0.52,0.34}

\node[pill] (in) {Input: Pool $\mathcal{X}_{\mathrm{pool}}$, Stage-1 $\UD$ $D_1$ ($n_1$ runs) \& $y(D_1)$, Stage-2 budget $n_2$, $(\alpha,\beta,B=50,\kappa=3.5)$};

\node[algstep, below=0.40cm of in] (s1) {\textbf{Step 1 (Surrogate \& Distortion):} Fit Stage-1 \texttt{KRRModel} $\hat{f}_1$ on $D_1$; score $\mathcal{X}_{\mathrm{pool}}$,\\
compute analytical LOOCV $e_i^{\LOO}$, mutational gradient $g(x)$ (Eq.~\ref{eq:grad}), and local distortion $d(x)$ (Eq.~\ref{eq:dist})};

\node[algstep, below=0.38cm of s1] (s2) {\textbf{Step 2 (Quantile Fibers):} Sort $\mathcal{X}_{\mathrm{pool}}$ by $\hat{f}_1$ (exact $y$ on $D_1$) into $B = 50$ equal-mass fibers $Q_1,\dots,Q_B$;\\
count $c_b^{(1)} = |D_1 \cap Q_b|$; compute Winsorized $\Delta\hat{y}_b$ and normalized fiber weights $\widetilde{W}_b(\alpha,\beta)$ (Eq.~\ref{eq:warped})};

\node[algstep, text width=10.6cm, below=0.82cm of s2] (l1_init) {\textbf{Initialize Binary Search:} $\tau_{\mathrm{lo}} \leftarrow 0$, \; $\tau_{\mathrm{hi}} \leftarrow 10^7$, \; $\mathrm{iter} \leftarrow 0$};

\node[algstep, text width=10.6cm, below=0.36cm of l1_init] (l1_mid) {Set $\tau \leftarrow \frac{1}{2}(\tau_{\mathrm{lo}} + \tau_{\mathrm{hi}})$; evaluate total shortfall\\
$S(\tau) = \sum_{b=1}^B \min\!\big(|Q_b\setminus D_1|,\; [\tau\widetilde{W}_b - c_b^{(1)}]_+\big)$};

\coordinate[below=0.45cm of l1_mid] (l1_row);
\node[dec, aspect=2.6, anchor=north] (l1_dec1) at ([xshift=-2.45cm]l1_row) {$\mathrm{iter} < 60$?};
\node[dec, aspect=2.6, anchor=north] (l1_dec2) at ([xshift=2.15cm]l1_row) {$S(\tau) < n_2$?};

\coordinate[below=0.48cm of l1_dec2.south] (l1_subrow);
\node[algsub, anchor=north] (l1_yes) at ([xshift=-1.65cm]l1_subrow) {$\tau_{\mathrm{lo}} \leftarrow \tau$};
\node[algsub, anchor=north] (l1_no) at ([xshift=1.65cm]l1_subrow) {$\tau_{\mathrm{hi}} \leftarrow \tau$};

\coordinate[below=0.58cm of l1_yes.south -| l1_mid] (l1_bot);
\node[algstep, text width=11.0cm, below=0.38cm of l1_bot] (l1_done) {\textbf{Finalize Integer Quotas:} Set $m_b \leftarrow \lfloor \min(|Q_b\setminus D_1|, [\tau_{\mathrm{hi}}\widetilde{W}_b - c_b^{(1)}]_+) \rfloor$\\
with largest-remainder rounding so $\sum_{b=1}^B m_b = n_2$ ($100\%$ of $D_1$ retained)};

\node[algstep, text width=10.6cm, below=0.82cm of l1_done] (l2_init) {\textbf{Initialize Stage-2 Selection:} $D_{\mathrm{curr}} \leftarrow D_1$, \; $n_{\mathrm{rem}} \leftarrow n_2$, \; $b \leftarrow 1$;\\
initialize RKHS caches $(\max K, \sum K^2)$ and $O(1)$ marginal coincidence tensors $C_J$};

\node[dec, aspect=3.3, below=0.42cm of l2_init] (l2_mb) {Active fiber quota $m_b > 0$?};

\node[algstep, text width=10.6cm, below=0.48cm of l2_mb] (l2_pick) {\textbf{Select Candidate:} $x^* \leftarrow \arg\min_{x \in \tilde{Q}_b \setminus D_{\mathrm{curr}}} J(x \mid D_{\mathrm{curr}})$\\
(Eqs.~\ref{eq:select}--\ref{eq:phidd}: RKHS repulsion + $O(1)$ $\DD$ potential $-$ distortion bonus)};

\node[algstep, text width=10.6cm, below=0.36cm of l2_pick] (l2_upd) {\textbf{Update State:} $D_{\mathrm{curr}} \leftarrow D_{\mathrm{curr}} \cup \{x^*\}$; update $C_J$ in $O(1)$ \& RKHS caches\\
across active fibers; $m_b \leftarrow m_b - 1$, \; $n_{\mathrm{rem}} \leftarrow n_{\mathrm{rem}} - 1$};

\node[dec, aspect=3.5, below=0.42cm of l2_upd] (l2_done) {All Stage-2 runs selected ($n_{\mathrm{rem}} = 0$)?};

\node[pill, below=0.72cm of l2_done] (out) {Output: Collision-Free $D_1$-Inclusive Design $D = D_1 \cup D_2$ ($|D| = n_1 + n_2$); Evaluate $y(D_2)$ \& Retrain $\hat{f}$};

\begin{pgfonlayer}{background}
  \node[fit=(l1_init)(l1_mid)(l1_dec1)(l1_dec2)(l1_yes)(l1_no), draw=orange!70!black, dashed, line width=0.85pt, rounded corners=6pt, fill=orange!2.5!white, inner xsep=12pt, inner ysep=15pt] (box1) {};
  \node[phase, text=orange!75!black] at ([xshift=10pt]box1.north west) {Loop 1: Water-Filling (Eq.~\ref{eq:waterfill})};

  \node[fit=(l2_init)(l2_mb)(l2_pick)(l2_upd)(l2_done), draw=teal!65!black, dashed, line width=0.85pt, rounded corners=6pt, fill=teal!2!white, inner xsep=12pt, inner ysep=15pt] (box2) {};
  \node[phase, text=teal!70!black] at ([xshift=10pt]box2.north west) {Loop 2: Round-Robin Selection};
\end{pgfonlayer}

\draw[arr] (in.south) -- (s1.north);
\draw[arr] (s1.south) -- (s2.north);
\draw[arr] (s2.south) -- (l1_init.north);
\draw[arr] (l1_init.south) -- (l1_mid.north);
\draw[arr] (l1_mid.south) -- ++(0,-0.20) -| (l1_dec1.north);

\draw[arr] (l1_dec1.east) -- node[lbl, above=2pt] {Yes} (l1_dec2.west);
\draw[arr] (l1_dec2.south) -- ++(0,-0.20) -| node[lbl, pos=0.24, left=2pt] {Yes} (l1_yes.north);
\draw[arr] (l1_dec2.south) -- ++(0,-0.20) -| node[lbl, pos=0.24, right=2pt] {No} (l1_no.north);

\coordinate (r1) at ([xshift=0.65cm]box1.east);
\coordinate (y1ret) at ([yshift=-0.26cm]l1_yes.south);
\draw[line width=1.0pt, draw=black!84] (l1_yes.south) -- (y1ret) -- (r1 |- y1ret);
\draw[line width=1.0pt, draw=black!84] (l1_no.south) -- (l1_no.south |- y1ret) -- (r1 |- y1ret);
\draw[arr] (r1 |- y1ret) -- (r1 |- l1_mid.east) node[lbl, pos=0.50, rotate=90, below=3pt] {$\mathrm{iter} \leftarrow \mathrm{iter} + 1$} -- (l1_mid.east);

\draw[arr] (l1_dec1.south) |- node[lbl, pos=0.18, left=3pt] {No} ([yshift=0.22cm]l1_done.north) -- (l1_done.north);
\draw[arr] (l1_done.south) -- (l2_init.north);

\draw[arr] (l2_init.south) -- (l2_mb.north);
\draw[arr] (l2_mb.south) -- node[lbl, right=3pt] {Yes} (l2_pick.north);
\draw[arr] (l2_pick.south) -- (l2_upd.north);
\draw[arr] (l2_upd.south) -- (l2_done.north);

\coordinate (r2) at ([xshift=0.65cm]box2.east);
\coordinate (l2) at ([xshift=-0.65cm]box2.west);
\draw[arr] (l2_mb.east) -- (r2 |- l2_mb.east) node[lbl, pos=0.52, above=2pt] {No (skip)} -- (r2 |- l2_done.east) -- (l2_done.east);
\draw[arr] (l2_done.west) -- (l2 |- l2_done.west) -- (l2 |- l2_mb.west) node[lbl, pos=0.50, rotate=90, above=3pt] {No ($b \leftarrow (b \bmod B) + 1$)} -- (l2_mb.west);

\draw[arr] (l2_done.south) -- node[lbl, right=4pt] {Yes} (out.north);
\end{tikzpicture}%
}
\caption{Step-by-step algorithm of Section~2.2 ($D_1$-inclusive Warped-Quantile $\hat{f}_1^{-1}(\UD)$ double sampling), presented in the nested-loop flowchart format of Figure~2 of \citet{Zhu2026}. Loop~1 solves the exact Stage-1--retaining water-filling equation via binary search; Loop~2 performs round-robin cross-fiber selection with $O(1)$ marginal tensor updates.}
\label{fig:algorithm}
\end{figure*}
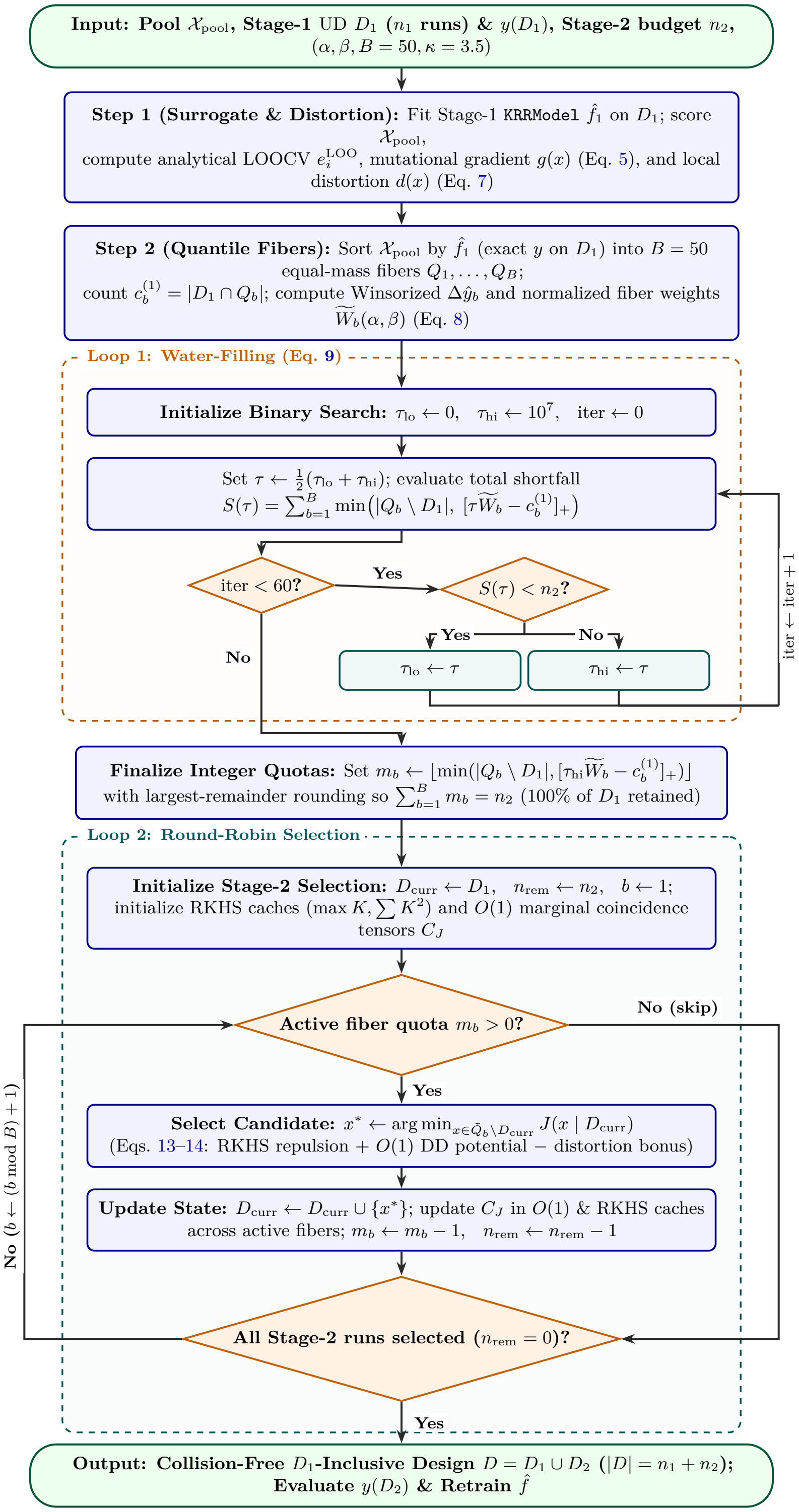

\subsubsection{Operational Stage-2 selection algorithm (Figure~\ref{fig:algorithm})}
To realize $D = D_1 \cup D_2$ without sequence clustering inside or across fibers, we execute round-robin passes over active fibers ($m_b > 0$), sequentially selecting $x^* \in \tilde{Q}_b \setminus D_{\mathrm{curr}}$ ($\tilde{Q}_b = Q_b$ for tetrapeptides; a deterministic $1{,}600$-sequence strided+high-distortion fiber reservoir for pentapeptides) minimizing the joint repulsion--uniformity--distortion criterion conditioned on $D_{\mathrm{curr}}$ (initialized at $D_1$):
\begin{equation}
\begin{aligned}
J(x \mid D_{\mathrm{curr}}) &= \max_{x'\in D_{\mathrm{curr}}} K(x,x') \\
&\quad + \gamma_K\!\left(\sum_{x'\in D_{\mathrm{curr}}} K(x,x')^2\right)^{1/2} \\
&\quad + \gamma_{\DD}\,\Phi_{\DD}(x \mid D_{\mathrm{curr}}) - \gamma_d \beta\,\frac{d(x)}{\bar{d}},
\end{aligned}
\label{eq:select}
\end{equation}
with $\gamma_K = 0.08$, $\gamma_{\DD} = 0.60$, and $\gamma_d = 0.04$, where $\Phi_{\DD}(x \mid D_{\mathrm{curr}})$ is the exact $O(1)$ incremental Discrete Discrepancy potential
\begin{equation}
\Phi_{\DD}(x \mid D_{\mathrm{curr}}) = \frac{1}{n_{\mathrm{curr}}}\sum_{k=1}^{s-1} 2^{-k} \sum_{|J| = k} C_J(x_J),
\label{eq:phidd}
\end{equation}
with $C_J(x_J)$ counting runs in $D_{\mathrm{curr}}$ coinciding with $x$ on coordinate subset $J$ (updated in $O(1)$ per accepted run; $k \le 3$ for $s = 4$ and $k \le 4$ for $s = 5$). The complete nested-loop algorithm---water-filling binary search (Loop~1) followed by round-robin cross-fiber RKHS + $O(1)$ $\DD$ selection (Loop~2)---is illustrated in Figure~\ref{fig:algorithm} in the structured flowchart format of Figure~2 of \citet{Zhu2026}. Here $\gamma_K, \gamma_{\DD}, \gamma_d$, $B = 50$, $(0.1, 0.9)$ Winsorization, and $\kappa = 3.5$ were fixed a priori and not tuned per design; choosing $(\alpha,\beta)$ automatically via Stage-1 LOOCV is left for future work (Section~5).

\subsection{Datasets, codebase audit, and surrogate evaluation protocol}

\paragraph{Tetrapeptide universe ($s = 4, N = 160{,}000$).}
Reconstructed from \texttt{UD-AI-Peptide/Supplementary Data} ($\AP$, $\log P$, $\pI$), audited alongside all $31$ \texttt{GenUD} splits, the fixed $10{,}000$-peptide test set, and published RF/SVM/Transformer predictions (\path{01_audit_baseline_data_and_models.py}). In addition, a constructive review of \texttt{models\_seq.py} and \texttt{main\_seq.py} identified five engineering refinements (proper \texttt{nn.LayerNorm} registration, bidirectional device-matched attention masking, an unconstrained standardized linear output head, per-batch warmup stepping, and checkpoint retention), provided as a drop-in module in \path{04_patched_transformer.py} (itemized in Supplementary Data; not re-benchmarked here because all experimental-design comparisons use the deterministic \texttt{KRRModel} protocol below).

\paragraph{Pentapeptide universe ($s = 5, N = 3{,}200{,}000$).}
Assembled from $20$ sharded CSV files (\texttt{32e6\_data1new.csv}--\texttt{32e6\_data20new.csv}, $160{,}000$ rows per shard) audited via \path{05_audit_pentapeptides_320w.cpp}, confirming exact coverage of all $20^5 = 3{,}200{,}000$ canonical pentapeptides with $0$ missing values and $0$ duplicates. We hold out a strictly disjoint fixed test set of $N_{\mathrm{test}} = 20{,}000$ pentapeptides (seed \texttt{202605}), restricting all training designs and candidate pools strictly to the remaining $3{,}180{,}000$ sequences.

\paragraph{Controlled surrogate and algebraic kernel acceleration.}
To isolate experimental design effects from deep-learning stochasticity, all comparisons use an identical deterministic sequence-only Kernel Ridge Regressor (\texttt{KRRModel}) combining positional Hamming, adjacent dipeptide, amino-acid composition, and sequence-only physicochemical kernels ($K = 0.55 K_{\mathrm{seq}} + 0.45 K_{\mathrm{phys}}$), solved exactly via Cholesky decomposition. Concretely, with $m_{\mathrm{pos}}$ positional mismatches, $m_{\mathrm{adj}}$ adjacent-pair mismatches, $d_{\mathrm{bag}}^2$ the squared distance between amino-acid composition (count) vectors, $d_{\mathrm{pos}}^2 = \sum_j \|c(a_j) - c(b_j)\|^2$ the positionwise physicochemical distance over six residue descriptors, and $d_{\Sigma}^2$ the squared distance between summed descriptors, $K_{\mathrm{seq}} = \exp(-\gamma_{\mathrm{pos}} m_{\mathrm{pos}} - 0.10\,m_{\mathrm{adj}} - \gamma_{\mathrm{bag}} d_{\mathrm{bag}}^2)$ and $K_{\mathrm{phys}} = \exp(-\gamma_{\mathrm{ph}} d_{\mathrm{pos}}^2 - 0.45\,\gamma_{\mathrm{ph}} d_{\Sigma}^2)$. All kernel hyperparameters $(\gamma_{\mathrm{pos}}, \gamma_{\mathrm{bag}}, \gamma_{\mathrm{ph}}, \lambda)$ are fixed a priori (never tuned per design): $(0.45, 0.18, 0.080, 0.025)$ for $s = 4$ $\AP$, $(0.35, 0.25, 0.120, 0.005)$ for $s = 4$ $\pI$, and $(0.40, 0.16, 0.065, 0.025)$ for $s = 5$ $\AP$. For $s = 5$, precomputing the $20\times 20$ residue distance matrix $D_{\mathrm{AA}}$ and exploiting $\|c(a) - c(b)\|_2^2 = \|c(a)\|_2^2 + \|c(b)\|_2^2 - 2\sum_{j=0}^4 c(b)_{a_j}$ accelerates single-pass exact scoring + analytical LOOCV of all $3{,}200{,}000$ pentapeptides to $71.3$\,s on 2 CPU cores (and $0.49$\,s for the exact 95-neighbor Hamming-1 gradient field). Alongside global $\RMSE$ and $R^2$, we track stratified bulk/tail/cliff $\RMSE$ and exact 1D Warnock response-range discrepancy \citep{Warnock1972}:
\begin{equation}
D_2^*(y(D)) = \left[\frac{1}{12n^2} + \frac{1}{n}\sum_{i=1}^n \left(u_{(i)} - \frac{2i-1}{2n}\right)^2\right]^{1/2},
\label{eq:warnock}
\end{equation}
where $u_{(1)} \le \dots \le u_{(n)}$ are the order statistics of the min--max normalized responses $u = (y - y_{\min})/(y_{\max} - y_{\min})$ computed over the full universe.

\subsection{Asymptotic MSE scaling laws and sample-size sufficiency inversion}

Extending the multi-budget sampling sensitivity framework of \citet{Yan2025} across both $20^4$ and $20^5$ sequence spaces, we determine how many peptides $n^*(\varepsilon)$---and what whole-space percentage $p^*(\varepsilon) = 100\% \times n^*(\varepsilon)/q^s$---suffice to reach any target $\MSE \le \varepsilon$ ($\MSE = \RMSE^2 = (1 - R^2)\sigma_Y^2$). We evaluate learning curves across $n \in \{400, 600, \dots, 8{,}000\}$ ($0.25\%$--$5.00\%$ of $160{,}000$ tetrapeptides; $0.0125\%$--$0.250\%$ of $3{,}200{,}000$ pentapeptides) alongside all $31$ published budgets $n \in \{1{,}000, 1{,}500, \dots, 16{,}000\}$ ($0.625\%$--$10.00\%$) from \citet{Zhu2026} (\path{07_mse_sample_size_sufficiency.cpp}, \path{08_invert_mse_sufficiency_curves.py}). Under SRS ($3$--$5$ seeds), one-shot \texttt{Fast-O(1)-DD-CE}, and balanced $50\%:50\%$ $D_1$-inclusive double sampling ($n_1 = \lfloor n/2\rfloor, n_2 = n - n_1$), generalization $\MSE$ follows an asymptotic power law:
\begin{equation}
\begin{aligned}
\MSE(n) &= \MSE_{\infty} + A\,n^{-\gamma}, \\
n^*(\varepsilon) &= \left(\frac{\varepsilon - \MSE_{\infty}}{A}\right)^{-1/\gamma},
\end{aligned}
\label{eq:mselaw}
\end{equation}
where $\MSE_{\infty} \ge 0$ reflects irreducible finite-box CGMD thermal variance plus unmodeled high-order epistasis, $A > 0$ is the design-dependent discrepancy prefactor (reduced by input $\UD$ and further reduced by inverse-response double sampling), and $\gamma > 0$ is the convergence exponent. For all empirical targets bracketed within $[n_{\min}, n_{\max}]$, we compute $n^*(\varepsilon)$ exactly via monotone running-minimum log--log interpolation, reserving Eq.~\eqref{eq:mselaw} (fitted by relative-error nonlinear grid search over $\MSE_\infty$ + log-linear OLS) for mild boundary extrapolation ($\le 2.2\,n_{\max}$).

Crucially, decomposing $f:\{0,\dots,q-1\}^s \to \R$ into discrete ANOVA epistatic orders $f(x) = f_0 + \sum_{j=1}^s f_j(x_j) + \sum_{1\le j<k\le s} f_{jk}(x_j,x_k) + \cdots$ explains why $p^*(\varepsilon)$ shrinks dramatically with peptide length $s$. When first-order residue effects and pairwise dipeptide interactions dominate, the effective parameter dimension grows polynomially as $d_{\mathrm{eff}}(s) = 1 + (q-1)s + (q-1)^2\binom{s}{2} = O(s^2 q^2)$ ($20$ parameters for purely additive $\log P$; $2{,}243$ up to order-2 at $s = 4$ vs.\ $3{,}706$ at $s = 5$, only a $1.65\times$ increase despite $20^s$ expanding $20\times$), implying $p^*(\varepsilon) = n^*(\varepsilon)/q^s = O(\mathrm{poly}(s)\,q^{-s})$.

\subsection{Full-universe cluster analysis and sampling-vs.-cluster comparison protocol}

To evaluate how well each sampling strategy represents the global physicochemical landscape and protects against worst-case subpopulation error, we perform exact full-universe clustering across both complete peptide libraries (\path{09_full_space_cluster_analysis.cpp}, \path{10_plot_cluster_analysis.py}):
\begin{itemize}
  \item \textbf{Standardized full-universe feature spaces:} Letting $z_v(x) = (v(x) - \mu_v)/\sigma_v$ denote whole-universe standardization, for all $160{,}000$ canonical tetrapeptides ($s = 4$) we form the complete $3\mathrm{D}$ target vector $z_4(x) = (z_{\AP}, z_{\log P}, z_{\pI}) \in \R^3$. Because our audit verified that tetrapeptide $\log P$ obeys an exact additive Wimley--White residue sum \citep[$\max|\mathrm{err}| = 1.78\times 10^{-15}$ across all $160{,}000$ sequences]{WimleyWhite1996}, we compute exact Wimley--White $\log P_{\mathrm{WW}}$, physiological net charge $Q_{\mathrm{net}}$, and aromatic residue count $\mathrm{Arom} = |\{j: x_j\in\{\mathrm{F},\mathrm{W},\mathrm{Y}\}\}|$ alongside CGMD $\AP$ across all $3{,}200{,}000$ pentapeptides ($s = 5$), forming the standardized $4\mathrm{D}$ biophysical vector $z_5(x) = (z_{\AP}, z_{\log P}, z_{Q}, z_{\mathrm{Arom}}) \in \R^4$.
  \item \textbf{Exact multi-start $k$-means++ and model selection:} Over $K \in \{4, 5, 6, 7, 8, 9, 10, 12\}$, we run OpenMP-parallel exact Lloyd $k$-means++ ($8$ restarts for $N = 160{,}000$, $4$ restarts for $N = 3{,}200{,}000$, up to $150$ iterations to convergence), scoring exact full-universe WCSS, Variance Explained ($R^2_{\mathrm{var}} = 1 - \mathrm{WCSS}/\mathrm{TSS}$), Calinski--Harabasz ($\CH$), Davies--Bouldin ($\DB$), and exact Silhouette ($\Sil$) over an $8{,}000$-point deterministic strided scaffold. Optimal clusters ($K = 7$ tetra; $K = 8$ penta) are ordered $C_1,\dots,C_K$ by descending mean $\AP$ and profiled via residue enrichment, medoid sequences, and rare-tail / $\pI$-cliff capture.
  \item \textbf{Quantitative sampling-vs.-cluster comparison:} For each deduplicated sample $D$ of effective size $n_{\mathrm{eff}}$ (with population shares $\pi_k = |C_k|/N$ and sample shares $\hat{\pi}_k = |D\cap C_k|/n_{\mathrm{eff}}$), we measure: (i) \emph{proportional fidelity and balance} via enrichment ratio $r_k = \hat{\pi}_k/\pi_k$, Total Variation $\TV = \frac{1}{2}\sum_{k=1}^K |\hat{\pi}_k - \pi_k|$, KL divergence, Pearson $\chi^2$, and normalized Shannon entropy $H_{\mathrm{norm}} = -\sum_k \hat{\pi}_k \ln\hat{\pi}_k / \ln K$; (ii) \emph{unsupervised cluster recovery} via fixed-partition centroid drift and de novo sample-only $k$-means++ evaluated by classifying all $N$ universe peptides to nearest sample-learned centroids and computing Adjusted Rand Index ($\ARI$) and Normalized Mutual Information ($\NMI$) under both unweighted ($\ARI_{\mathrm{U}}$) and design-based quantile-fiber Horvitz--Thompson weighted ($\ARI_{\mathrm{HT}}$, $w_i \propto |Q_{b(i)}|/|D\cap Q_{b(i)}|$ computed solely from Stage-1 $\hat{f}_1$ fibers without oracle cluster labels; $w_i = 1$ for uniform/SRS designs) clustering; and (iii) \emph{local geometric coverage and minimax predictive accuracy} via within-cluster 1-NN quantization cover radius $\Cov_k(D) = |T_k|^{-1}\sum_{x\in T_k}\min_{x'\in D}\|z(x)-z(x')\|_2$ and per-cluster KRR test $\RMSE$ (Global, Macro-Cluster, and Worst-Cluster $\RMSE$) on the fixed held-out test sets.
\end{itemize}

\section{Results}

\subsection{Baseline audit of tetrapeptide and pentapeptide response distributions and published models}

Exact dataset audits reveal pronounced pushforward concentration across both sequence spaces:
\begin{itemize}
  \item \textbf{Tetrapeptides ($160{,}000$):} $\log P$ has $0.000000$ spread across sequence permutations of identical amino-acid multisets (an exact 20-parameter linear sum), whereas $\pI$ (max spread $1.1942$) and CGMD $\AP$ ($\mu = 1.8596, \sigma = 0.2503$, max spread $0.5246$) exhibit strong order effects. Nearly half ($44.88\%$) of $\AP$ values lie in $[1.7,2.0]$, while $\AP < 1.5$ ($7.95\%$), $\AP > 2.3$ ($2.61\%$), and $\pI\in[4.0,4.5]$ ($154$ sequences, $0.096\%$) are sparse. Unconstrained \texttt{GenUD} produced $11$, $58$, $183$, and $766$ duplicate rows ($6$, $17$, $56$, and $239$ exact train--validation overlaps) at $n = 2{,}000$, $4{,}500$, $8{,}000$, and $16{,}000$, respectively.
  \item \textbf{Pentapeptides ($3{,}200{,}000$):} $\AP$ ($\mu = 1.7727, \sigma = 0.2792$, range $[0.8952, 2.4496]$, median $1.8286$, $p_5 = 1.2141$, $p_{95} = 2.1509$) exhibits stronger epistasis across all $42{,}504$ amino-acid multisets (max permutation spread $0.6014$, mean $0.1972$) and steeper concentration: $46.29\%$ ($1{,}481{,}236$) fall in $[1.7,2.0]$, while high-aggregation self-assembly candidates shrink to $0.45\%$ ($14{,}390$ with $\AP > 2.3$) and $0.01\%$ ($411$ with $\AP > 2.4$).
\end{itemize}

Table~\ref{tab:audit} confirms that published one-shot \texttt{GenUD} models suffer $2.0\times$--$3.5\times$ higher tail $\RMSE$ on tetrapeptide $\AP$, while RF and SVM errors on the $0.096\%$ $\pI\in[4.0,4.5]$ cliff \emph{worsen} as $n$ increases from $1{,}000$ to $16{,}000$.

\subsection{Sub-\texorpdfstring{50\,ms}{50 ms} fast UD construction across \texorpdfstring{$s=4$ and $s=5$}{s=4 and s=5}}

Tables~\ref{tab:fastud4} and~\ref{tab:fastud5} benchmark our fast $\UD$ constructors on tetrapeptides ($s = 4$) and pentapeptides ($s = 5$). At $s = 4, n = 16{,}000$, \texttt{Fast-Algebraic-OA} finishes in $23.40$\,ms with $0$ duplicates (vs.\ $766$ duplicates in \texttt{Paper-GenUD}), lower $\MD$ ($0.070457$ vs.\ $0.070550$), and $5.5\times$ lower categorical $\DD$ ($0.001875$ vs.\ $0.010232$). At $s = 5$, our unaliased \texttt{Fast-Algebraic-OA2} ($n = 2{,}000, 4{,}000$) runs in $19.6$--$22.0$\,ms with exact $0.00$ 1D/2D deviations and low 3D deviation ($0.75$--$1.50$), while the $[5,3,3]$ MDS code \texttt{Fast-Algebraic-OA3} ($n = 8{,}000, 16{,}000, 32{,}000$) achieves \emph{exact $0.00$ 1D, 2D, and 3D deviations} in $19.3$--$25.8$\,ms and $3.7\times$ lower $\DD$ than SRS at $n = 32{,}000$. Across every sample size, \texttt{Fast-O(1)-DD-CE} completes $40{,}000$ collision-free swaps in $41$--$47$\,ms.

\subsection{Tetrapeptide double sampling: \texorpdfstring{$\AP$ and multimodal $\pI$}{AP and multimodal pI}}

An ablation of naive equal-width response binning $\hat{f}_1^{-1}(I_b)$ without quantile warping or RKHS repulsion confirmed micro-fiber collapse: at $n = 2{,}000$, it lowered $D_2^*$ from $0.1571$ to $0.0834$ yet \emph{degraded} global $\AP$ $\RMSE$ from $0.0738$ to $0.0794$. With our Warped-Quantile + Water-Filling + RKHS Repulsion formulation, $D_1$-inclusive double sampling strictly outperforms one-shot \texttt{GenUD} across every metric (Tables~\ref{tab:tetra_ap} and~\ref{tab:tetra_pi}):
\begin{itemize}
  \item \textbf{Tetrapeptide $\AP$ (Table~\ref{tab:tetra_ap}):} At $n = 2{,}000$ ($1{,}000 + 1{,}000$), Warped $\hat{f}_1^{-1}(\UD)$ ($\alpha = 0.65, \beta = 0.70$) lowers global $\RMSE$ from $0.0738$ to \textbf{0.0669} ($R^2 = 0.9267$)---matching one-shot \texttt{GenUD\_3000} ($0.0666$) with \textbf{1,000 fewer CGMD simulations (33\% savings)}---while reducing low-tail $\RMSE$ by $24.5\%$ ($0.1365 \to 0.1031$) and high-tail $\RMSE$ by $16.7\%$ ($0.1014 \to 0.0845$, beating even one-shot \texttt{GenUD\_4000}'s $0.0900$).
  \item \textbf{Tetrapeptide $\pI$ (Table~\ref{tab:tetra_pi}):} At $n = 2{,}000$, Pure Quantile $\hat{f}_1^{-1}(\UD)$ triples training coverage of the $0.096\%$ $[4.0,4.5]$ cliff ($4 \to 11$ peptides) and slashes cliff $\RMSE$ by \textbf{72.9\%} ($0.6109 \to 0.1653$). At $n = 3{,}000$, double sampling ($0.2758, R^2 = 0.9811$) outperforms one-shot \texttt{GenUD\_4000} ($0.2820$) globally while reducing cliff $\RMSE$ by $61.1\%$ ($0.3711 \to 0.1445$ at $\alpha = 0.65, \beta = 0.70$).
\end{itemize}

\begin{table*}[t]
\centering
\caption{Tetrapeptide Aggregation Propensity ($\AP$) fixed-test $\RMSE$ ($N_{\mathrm{test}} = 10{,}000$) under controlled \texttt{KRRModel}. Top rows use Paper \texttt{UD\_1000} as Stage-1 $D_1$; Fast-UD rows use collision-free \texttt{Fast-OA} or \texttt{Fast-O(1)-DD-CE} ($n_1 = 1{,}000$). Mean$\pm$SD across 5 seeds is shown for stochastic one-shot designs (3 seeds for \texttt{Fast-DD-CE\_1000} + Warped at $n = 2{,}000$; seed 2026 at $n = 3{,}000$; `---' in \texttt{Tail~$N$} indicates multi-seed averages or supplementary runs where integer tail counts were not tabulated).}
\label{tab:tetra_ap}
\footnotesize
\resizebox{\textwidth}{!}{%
\begin{tabular}{rlcccccccc}
\toprule
Total $n$ & Sampling Design & Global & $R^2$ & Low ($<1.5$) & High ($>2.3$) & Outer 10\% & Bulk ($[1.7,2.0]$) & $D_2^*$ & Tail $N$ \\
\midrule
1,000 & Stage-1 Only: Paper \texttt{UD\_1000} ($D_1$) & 0.0881 & 0.8731 & 0.1906 & 0.1182 & 0.1719 & 0.0674 & 0.1568 & 95 \\
\midrule
\multirow{12}{*}{2,000} & \texttt{SRS\_2000} (5-seed mean$\pm$SD) & 0.0727$\pm$0.0015 & 0.9135 & 0.1317$\pm$0.0095 & 0.0968$\pm$0.0041 & 0.1254$\pm$0.0067 & 0.0631$\pm$0.0015 & 0.1530 & --- \\
 & Paper One-Shot \texttt{GenUD\_2000} & 0.0738 & 0.9109 & 0.1365 & 0.1014 & 0.1287 & 0.0623 & 0.1571 & 190 \\
 & One-Shot \texttt{Fast-OA\_2000} & 0.0702 & 0.9194 & 0.1111 & 0.0973 & 0.1093 & 0.0633 & 0.1516 & 216 \\
 & One-Shot \texttt{Fast-DD-CE\_2000} (5-seed) & 0.0703$\pm$0.0007 & 0.9191 & 0.1212$\pm$0.0034 & 0.0940$\pm$0.0062 & 0.1165$\pm$0.0036 & 0.0617$\pm$0.0007 & 0.1525 & --- \\
 & $D_1$ + Greedy Top-$n_2$ Distortion & 0.0794 & 0.8967 & 0.1361 & 0.1273 & 0.1353 & 0.0675 & 0.1904 & 928 \\
 & $D_1$ + Output Space-Filling (OSFD) & 0.0674 & 0.9257 & 0.0988 & 0.0925 & 0.0995 & 0.0615 & 0.1098 & 456 \\
 & $D_1$ + Quantile-$\UD$ ($\alpha = 0, \beta = 0$) & 0.0696 & 0.9207 & 0.1282 & 0.0900 & 0.1197 & \textbf{0.0586} & 0.1498 & 233 \\
 & $D_1$ + Warped $\hat{f}_1^{-1}(\UD)$ ($0.35, 0.50$) & 0.0688 & 0.9226 & 0.1166 & 0.0905 & 0.1113 & 0.0602 & 0.1363 & 301 \\
 & $D_1$ + Warped $\hat{f}_1^{-1}(\UD)$ ($0.65, 0.70$) & 0.0669 & 0.9267 & 0.1031 & \textbf{0.0845} & 0.0999 & 0.0609 & 0.1223 & 392 \\
 & $D_1$ + Pure Quantile $\hat{f}_1^{-1}(\UD)$ ($1, 0$) & 0.0676 & 0.9253 & 0.0967 & 0.0880 & 0.0971 & 0.0620 & \textbf{0.1084} & 458 \\
 & \texttt{Fast-OA\_1000} + Warped ($0.65, 0.70$) & 0.0684 & 0.9234 & \textbf{0.0847} & 0.0899 & \textbf{0.0899} & 0.0655 & 0.1181 & 411 \\
 & \texttt{Fast-DD-CE\_1000} + Warped (3-seed) & \textbf{0.0660$\pm$0.0006} & \textbf{0.9287} & 0.0934$\pm$0.0058 & 0.0899$\pm$0.0035 & 0.0955$\pm$0.0041 & 0.0613$\pm$0.0007 & 0.1208 & --- \\
\midrule
\multirow{12}{*}{3,000} & \texttt{SRS\_3000} (5-seed mean$\pm$SD) & 0.0667$\pm$0.0003 & 0.9272 & 0.1070$\pm$0.0032 & 0.0944$\pm$0.0054 & 0.1065$\pm$0.0019 & 0.0600$\pm$0.0006 & 0.1539 & --- \\
 & Paper One-Shot \texttt{GenUD\_3000} & 0.0666 & 0.9274 & 0.1067 & 0.0999 & 0.1070 & 0.0599 & 0.1550 & 313 \\
 & One-Shot \texttt{Fast-OA\_3000} & 0.0642 & 0.9326 & 0.0947 & 0.0939 & 0.0977 & 0.0591 & 0.1525 & 316 \\
 & One-Shot \texttt{Fast-DD-CE\_3000} (5-seed) & 0.0656$\pm$0.0006 & 0.9296 & 0.1011$\pm$0.0028 & 0.0904$\pm$0.0026 & 0.1011$\pm$0.0020 & 0.0600$\pm$0.0008 & 0.1531 & --- \\
 & $D_1$ + Greedy Top-$n_2$ Distortion & 0.0769 & 0.9034 & 0.1185 & 0.1290 & 0.1245 & 0.0676 & 0.2352 & 1,615 \\
 & $D_1$ + Output Space-Filling (OSFD) & 0.0638 & 0.9334 & 0.0760 & 0.0888 & 0.0844 & 0.0604 & 0.1052 & 728 \\
 & $D_1$ + Quantile-$\UD$ ($\alpha = 0, \beta = 0$) & 0.0656 & 0.9295 & 0.1101 & 0.0861 & 0.1060 & \textbf{0.0582} & 0.1473 & 381 \\
 & $D_1$ + Warped $\hat{f}_1^{-1}(\UD)$ ($0.35, 0.50$) & 0.0644 & 0.9321 & 0.0953 & 0.0894 & 0.0962 & 0.0588 & 0.1323 & 496 \\
 & $D_1$ + Warped $\hat{f}_1^{-1}(\UD)$ ($0.65, 0.70$) & 0.0638 & 0.9335 & 0.0864 & 0.0884 & 0.0906 & 0.0597 & 0.1191 & 611 \\
 & $D_1$ + Pure Quantile $\hat{f}_1^{-1}(\UD)$ ($1, 0$) & 0.0636 & 0.9338 & 0.0758 & \textbf{0.0833} & \textbf{0.0823} & 0.0609 & \textbf{0.1048} & 736 \\
 & \texttt{Fast-OA\_1000} + Warped ($0.65, 0.70$) & 0.0643 & 0.9323 & \textbf{0.0744} & 0.0878 & 0.0825 & 0.0623 & 0.1151 & 646 \\
 & \texttt{Fast-DD-CE\_1000} + Warped ($0.65, 0.70$) & \textbf{0.0633} & \textbf{0.9344} & 0.0781 & 0.0919 & 0.0857 & 0.0607 & 0.1182 & --- \\
\bottomrule
\end{tabular}%
}
\end{table*}

\begin{table*}[t]
\centering
\caption{Tetrapeptide Isoelectric Point ($\pI$) fixed-test $\RMSE$ ($N_{\mathrm{test}} = 10{,}000$) under controlled \texttt{KRRModel}, including two-stage baselines (\texttt{Greedy Top-$n_2$ Distortion}, \texttt{OSFD}), 5-seed stochastic one-shot baselines, and collision-free Fast-UD Stage-1 double-sampling rows (`---' in \texttt{Cliff~$N$} indicates multi-seed averages or supplementary runs where integer cliff counts were not tabulated).}
\label{tab:tetra_pi}
\footnotesize
\resizebox{\textwidth}{!}{%
\begin{tabular}{rlcccccccc}
\toprule
Total $n$ & Sampling Design & Global & $R^2$ & Cliff $[4,4.5]$ & Trans $[3.8,4.8]$ & Basic ($>9.8$) & Bulk & $D_2^*$ & Cliff $N$ \\
\midrule
1,000 & Stage-1 Only: Paper \texttt{UD\_1000} ($D_1$) & 0.4457 & 0.9505 & 0.5356 & 0.4679 & 0.9084 & 0.3958 & 0.1509 & 3 / 50 \\
\midrule
\multirow{12}{*}{2,000} & \texttt{SRS\_2000} (5-seed mean$\pm$SD) & 0.3477$\pm$0.0057 & 0.9699 & 0.5916$\pm$0.1413 & 0.3877$\pm$0.0262 & 0.6562$\pm$0.0476 & 0.3180$\pm$0.0040 & 0.1515 & --- \\
 & Paper One-Shot \texttt{GenUD\_2000} & 0.3462 & 0.9701 & 0.5469 & 0.3924 & 0.6061 & 0.3204 & 0.1544 & 1 / 73 \\
 & One-Shot \texttt{Fast-OA\_2000} & 0.3255 & 0.9736 & 0.5751 & 0.3497 & 0.5096 & 0.3193 & 0.1551 & 2 / 77 \\
 & One-Shot \texttt{Fast-DD-CE\_2000} (5-seed) & 0.3349$\pm$0.0039 & 0.9721 & 0.4740$\pm$0.0860 & 0.3517$\pm$0.0102 & 0.6287$\pm$0.0137 & 0.3122$\pm$0.0053 & 0.1546 & --- \\
 & $D_1$ + Greedy Top-$n_2$ Distortion & 0.4147 & 0.9572 & 0.6457 & 0.5330 & 0.5737 & 0.3739 & \textbf{0.0711} & 3 / 50 \\
 & $D_1$ + Output Space-Filling (OSFD) & 0.3105 & 0.9760 & \textbf{0.1187} & 0.2759 & 0.4589 & 0.3156 & 0.0944 & 9 / 126 \\
 & $D_1$ + Quantile-$\UD$ ($\alpha = 0, \beta = 0$) & 0.3192 & 0.9746 & 0.1699 & 0.2891 & 0.4861 & 0.3227 & 0.1448 & 6 / 96 \\
 & $D_1$ + Warped $\hat{f}_1^{-1}(\UD)$ ($0.35, 0.50$) & 0.3141 & 0.9754 & 0.2530 & 0.2850 & 0.4807 & 0.3170 & 0.1266 & 8 / 107 \\
 & $D_1$ + Warped $\hat{f}_1^{-1}(\UD)$ ($0.65, 0.70$) & 0.3101 & 0.9760 & 0.3189 & 0.2808 & 0.4594 & 0.3151 & 0.1078 & 8 / 115 \\
 & $D_1$ + Pure Quantile $\hat{f}_1^{-1}(\UD)$ ($1, 0$) & 0.3090 & 0.9762 & 0.1653 & 0.2821 & 0.4771 & \textbf{0.3113} & 0.0966 & \textbf{11 / 125} \\
 & \texttt{Fast-OA\_1000} + Warped ($0.65, 0.70$) & 0.3091 & 0.9762 & 0.2698 & 0.2741 & \textbf{0.4314} & 0.3186 & 0.1088 & 7 / 103 \\
 & \texttt{Fast-DD-CE\_1000} + Warped ($0.65, 0.70$) & \textbf{0.3048} & \textbf{0.9769} & 0.2716 & \textbf{0.2686} & 0.4360 & 0.3126 & 0.1015 & --- \\
\midrule
\multirow{12}{*}{3,000} & \texttt{SRS\_3000} (5-seed mean$\pm$SD) & 0.3049$\pm$0.0044 & 0.9768 & 0.4737$\pm$0.0978 & 0.3199$\pm$0.0287 & 0.5432$\pm$0.0224 & 0.2910$\pm$0.0034 & 0.1573 & --- \\
 & Paper One-Shot \texttt{GenUD\_3000} & 0.3070 & 0.9765 & 0.3711 & 0.3193 & 0.5180 & 0.2955 & 0.1553 & 4 / 114 \\
 & One-Shot \texttt{Fast-OA\_3000} & 0.2924 & 0.9787 & 0.4709 & 0.3130 & 0.4679 & 0.2853 & 0.1534 & 2 / 116 \\
 & One-Shot \texttt{Fast-DD-CE\_3000} (5-seed) & 0.2957$\pm$0.0031 & 0.9782 & 0.3793$\pm$0.0298 & 0.3099$\pm$0.0203 & 0.5252$\pm$0.0107 & \textbf{0.2828$\pm$0.0030} & 0.1553 & --- \\
 & $D_1$ + Greedy Top-$n_2$ Distortion & 0.4022 & 0.9597 & 0.5955 & 0.5454 & 0.4577 & 0.3653 & 0.0963 & 3 / 50 \\
 & $D_1$ + Output Space-Filling (OSFD) & 0.2788 & 0.9806 & 0.2236 & 0.2104 & 0.3712 & 0.2891 & \textbf{0.0862} & \textbf{13 / 208} \\
 & $D_1$ + Quantile-$\UD$ ($\alpha = 0, \beta = 0$) & 0.2816 & 0.9802 & \textbf{0.1233} & 0.2364 & 0.4096 & 0.2907 & 0.1478 & 9 / 140 \\
 & $D_1$ + Warped $\hat{f}_1^{-1}(\UD)$ ($0.35, 0.50$) & 0.2796 & 0.9805 & 0.1925 & 0.2257 & 0.3906 & 0.2884 & 0.1170 & 10 / 160 \\
 & $D_1$ + Warped $\hat{f}_1^{-1}(\UD)$ ($0.65, 0.70$) & 0.2780 & 0.9808 & 0.1445 & 0.2205 & 0.3656 & 0.2881 & 0.0955 & 11 / 190 \\
 & $D_1$ + Pure Quantile $\hat{f}_1^{-1}(\UD)$ ($1, 0$) & \textbf{0.2758} & \textbf{0.9811} & 0.1806 & \textbf{0.2097} & 0.3889 & 0.2848 & 0.0878 & 11 / 207 \\
 & \texttt{Fast-OA\_1000} + Warped ($0.65, 0.70$) & 0.2819 & 0.9802 & 0.2023 & 0.2307 & \textbf{0.3571} & 0.2973 & 0.1004 & 11 / 169 \\
 & \texttt{Fast-DD-CE\_1000} + Warped ($0.65, 0.70$) & 0.2759 & 0.9810 & 0.1808 & 0.2276 & 0.3681 & 0.2886 & 0.0958 & --- \\
\midrule
\textit{4,000} & \textit{Ref: Paper One-Shot \texttt{GenUD\_4000}} & \textit{0.2820} & \textit{0.9802} & \textit{0.3982} & \textit{0.2575} & \textit{0.4990} & \textit{0.2697} & \textit{0.1556} & \textit{3 / 164} \\
\bottomrule
\end{tabular}%
}
\end{table*}

\noindent\textbf{Two-stage baselines and Fast-UD Stage-1 validation:} Two-stage ablation controls using the identical $D_1$ and Stage-1 \texttt{KRRModel} clarify why both response stratification and input space-filling are essential (Tables~\ref{tab:tetra_ap}--\ref{tab:tetra_pi}). Pure active-learning exploitation (\texttt{Greedy Top-$n_2$ Distortion}) severely degrades global $\RMSE$ ($0.0794$ on $\AP$ and $0.4147$ on $\pI$ at $n = 2{,}000$, worse than SRS) because it clusters Stage-2 runs into redundant high-gradient pockets and completely misses the narrow $\pI \in [4.0, 4.5]$ cliff ($0.6457$). Pure \texttt{Output Space-Filling (OSFD)} ($\alpha = 1, \beta = 0, \gamma_{\DD} = 0$) is a strong competitor ($0.0674$ on $\AP$, $0.3105$ / cliff $0.1187$ on $\pI$ at $n = 2{,}000$), yet adding $\DD$ repulsion and distortion weighting in Warped $\hat{f}_1^{-1}(\UD)$ improves global and high-tail $\AP$ accuracy ($0.0669$, High $>2.3$: $0.0845$ vs.\ $0.0925$). Finally, replacing Paper \texttt{UD\_1000} with our sub-50\,ms collision-free \texttt{Fast-O(1)-DD-CE\_1000} Stage-1 improves performance even further, reaching $\AP$ Global $\RMSE = \mathbf{0.0660 \pm 0.0006}$ (3-seed) at $n = 2{,}000$ and $\mathbf{0.0633}$ at $n = 3{,}000$, and $\pI$ Global $\RMSE = \mathbf{0.3048}$ at $n = 2{,}000$ and $0.2759$ (cliff $0.1808$) at $n = 3{,}000$---well outside the 5-seed SRS and one-shot \texttt{Fast-DD-CE} error bars.

\subsection{Extension to the complete \texorpdfstring{$3{,}200{,}000$}{3,200,000}-pentapeptide \texorpdfstring{$\AP$}{AP} universe}

Table~\ref{tab:penta_ap} extends our $D_1$-inclusive double-sampling evaluation across all $3{,}200{,}000$ pentapeptides using Stage-1 $D_1$ (\texttt{Fast-O(1)-DD-CE}, $n_1 = 1{,}600$, initial $R^2 = 0.9091$) evaluated on the strictly disjoint $20{,}000$-pentapeptide fixed test set:
\begin{enumerate}
  \item \textbf{Dominant global and tail accuracy at balanced $50\%:50\%$ budget ($n = 3{,}200 = 1{,}600 + 1{,}600$):} First, unaliased one-shot \texttt{Fast-O(1)-DD-CE\_3200} ($0.0652 \pm 0.0005$ across 5 seeds; $0.0653$ on seed 2026) outperforms both SRS ($0.0670 \pm 0.0014$) and \texttt{Fast-OA2\_3200} ($0.0664$). Second, $D_1$-inclusive Warped $\hat{f}_1^{-1}(\UD)$ ($\alpha = 0.65, \beta = 0.70$) lowers global $\RMSE$ further to \textbf{0.0625} ($R^2 = 0.9501$), strictly beating all three one-shot baselines. Pure Quantile $\hat{f}_1^{-1}(\UD)$ ($\alpha = 1, \beta = 0$) cuts response discrepancy nearly in half ($0.1411 \to 0.0754$), quadruples training coverage of ultra-rare self-assembling pentapeptides ($\AP > 2.30$: $15 \to 60$), reduces low-$5\%$ tail $\RMSE$ by $19.3\%$ vs.\ 5-seed \texttt{Fast-DD-CE} ($0.1234 \to 0.0996$; $-24.7\%$ vs.\ SRS), outer-$10\%$ extreme $\RMSE$ by $19.1\%$ ($0.0927 \to 0.0750$), and \textbf{top-0.45\% ($\bm{\AP > 2.3}$) $\bm{\RMSE}$ by 38.8\% vs.\ 5-seed $\bm{\UD}$ ($\bm{0.0503 \to 0.0308}$; $-$30.6\% vs.\ seed-2026 $\bm{0.0444}$)}---already surpassing even a $6{,}000$-sample one-shot $\UD$ ($0.0352$) with \textbf{47\% fewer simulations}.
  \item \textbf{Extreme tail dominance and Stage-1 refresh regime at $n = 4{,}800$ ($1{,}600 + 3{,}200$):} At $n = 4{,}800$, $D_1$-inclusive Pure Quantile $\hat{f}_1^{-1}(\UD)$ beats not only all $n = 4{,}800$ baselines but also the \textbf{$\bm{n = 6{,}000}$ one-shot $\bm{\UD}$ reference} on \emph{every tail stratum}: Low $5\%$ ($0.0789$ vs.\ $0.0969$ at $4{,}800$ and $0.0862$ at $6{,}000$), High $>2.2$ ($0.0238$ vs.\ $0.0300$ and $0.0270$), Top $0.45\%$ $>2.3$ (\textbf{0.0276} vs.\ $0.0411$ [$-32.8\%$ vs.\ 5-seed; $-41.4\%$ vs.\ seed-2026 $0.0471$] and $0.0352$ [$-21.6\%$]), and Outer $10\%$ ($0.0596$ vs.\ $0.0731$ and $0.0651$). Two additional controls clarify the $n = 4{,}800$ global regime. First, 5-seed evaluation shows that single-seed \texttt{Fast-DD-CE\_4800} ($0.0548$, seed 2026) lies $1.6$ SD below its 5-seed mean ($0.0559 \pm 0.0007$; Top-$0.45\%$ tail $0.0411 \pm 0.0057$), while \texttt{SRS\_4800} averages $0.0570 \pm 0.0005$ (tail $0.0448 \pm 0.0046$). Second, explicitly running a \textbf{3-stage sequential design ($1{,}600 \to 3{,}200 \to 4{,}800$)}---refitting \texttt{KRRModel5} and re-scoring all $3.2\times 10^6$ pentapeptides at $n = 3{,}200$ ($142.5$\,s) before selecting the final $1{,}600$ runs---modestly lowers global $\RMSE$ from $0.0564 \to \mathbf{0.0562}$ (within $0.4$ SD of the 5-seed one-shot \texttt{Fast-DD-CE\_4800} mean) and bulk $\RMSE$ from $0.0521 \to 0.0518$ while preserving large tail gains (Low $5\%$: $0.0848$; Top $0.45\%$: $0.0312$). Thus, the slight $0.0003$--$0.0005$ global difference at $n = 4{,}800$ reflects the intentional bulk-vs.-tail budget trade-off rather than Stage-1 surrogate staleness. As in tetrapeptides, \texttt{Greedy Top-$n_2$ Distortion} fails ($0.0810$ at $n = 3{,}200$; $0.0803$ at $n = 4{,}800$), whereas \texttt{OSFD} ($0.0638$ / $0.0569$) trails Warped $\hat{f}_1^{-1}(\UD)$ globally ($0.0625$ / $0.0562$--$0.0564$) while matching extreme-tail $\RMSE$ ($0.0307$ / $0.0269$).
\end{enumerate}

\begin{table*}[t]
\centering
\caption{Pentapeptide Aggregation Propensity ($\AP$) fixed-test $\RMSE$ across the complete $3{,}200{,}000$-sequence universe ($N_{\mathrm{test}} = 20{,}000$; Stage-1 $D_1$: \texttt{Fast-O(1)-DD-CE}, $n_1 = 1{,}600$). Includes two-stage baselines (\texttt{Greedy Top-$n_2$ Distortion}, \texttt{OSFD}), 5-seed mean$\pm$SD for \texttt{SRS} and one-shot \texttt{Fast-DD-CE} (single-seed 2026 runs noted in Section~3.4; `---' in \texttt{Hi~$N$} denotes multi-seed averages where single-realization integer counts are omitted), and the 3-stage $1{,}600 \to 3{,}200 \to 4{,}800$ sequential design.}
\label{tab:penta_ap}
\footnotesize
\resizebox{\textwidth}{!}{%
\begin{tabular}{rlccccccccc}
\toprule
Total $n$ & Sampling Design & Global & $R^2$ & Low 5\% & High ($>2.2$) & Top 0.45\% ($>2.3$) & Outer 10\% & Bulk ($[1.7,2.0]$) & $D_2^*$ & Hi $N$ ($>2.2/>2.3$) \\
\midrule
1,600 & Stage-1 Only: \texttt{Fast-DD-CE\_1600} ($D_1$) & 0.0845 & 0.9091 & 0.1850 & 0.0446 & 0.0610 & 0.1377 & 0.0678 & 0.1391 & 38 / 8 \\
\midrule
\multirow{9}{*}{3,200} & \texttt{SRS\_3200} (5-seed mean$\pm$SD) & 0.0670$\pm$0.0014 & 0.9428 & 0.1322$\pm$0.0088 & 0.0384$\pm$0.0036 & 0.0549$\pm$0.0097 & 0.0992$\pm$0.0063 & 0.0535$\pm$0.0016 & 0.1425 & --- \\
 & One-Shot \texttt{Fast-OA2\_3200} & 0.0664 & 0.9437 & 0.1255 & 0.0371 & 0.0476 & 0.0943 & 0.0531 & 0.1439 & 90 / 12 \\
 & One-Shot \texttt{Fast-DD-CE\_3200} (5-seed) & 0.0652$\pm$0.0005 & 0.9458 & 0.1234$\pm$0.0030 & 0.0360$\pm$0.0019 & 0.0503$\pm$0.0059 & 0.0927$\pm$0.0021 & 0.0533$\pm$0.0009 & 0.1411 & --- \\
 & $D_1$ + Greedy Top-$n_2$ Distortion & 0.0810 & 0.9163 & 0.1591 & 0.0568 & 0.0765 & 0.1220 & 0.0699 & 0.1487 & 38 / 8 \\
 & $D_1$ + Output Space-Filling (OSFD) & 0.0638 & 0.9481 & 0.1040 & \textbf{0.0287} & \textbf{0.0307} & 0.0781 & 0.0573 & \textbf{0.0748} & \textbf{260 / 62} \\
 & $D_1$ + Quantile-$\UD$ ($\alpha = 0, \beta = 0$) & 0.0644 & 0.9472 & 0.1213 & 0.0319 & 0.0374 & 0.0907 & \textbf{0.0518} & 0.1274 & 111 / 28 \\
 & $D_1$ + Warped $\hat{f}_1^{-1}(\UD)$ ($0.35, 0.50$) & 0.0630 & 0.9495 & 0.1093 & 0.0328 & 0.0369 & 0.0824 & 0.0540 & 0.1063 & 136 / 35 \\
 & $D_1$ + Warped $\hat{f}_1^{-1}(\UD)$ ($0.65, 0.70$) & \textbf{0.0625} & \textbf{0.9501} & 0.1006 & 0.0329 & 0.0358 & 0.0765 & 0.0564 & 0.0865 & 166 / 43 \\
 & $D_1$ + Pure Quantile $\hat{f}_1^{-1}(\UD)$ ($1, 0$) & 0.0630 & 0.9494 & \textbf{0.0996} & 0.0291 & 0.0308 & \textbf{0.0750} & 0.0573 & 0.0754 & 255 / 60 \\
\midrule
\multirow{10}{*}{4,800} & \texttt{SRS\_4800} (5-seed mean$\pm$SD) & 0.0570$\pm$0.0005 & 0.9586 & 0.1003$\pm$0.0021 & 0.0314$\pm$0.0014 & 0.0448$\pm$0.0046 & 0.0757$\pm$0.0017 & 0.0471$\pm$0.0006 & 0.1421 & --- \\
 & One-Shot \texttt{Fast-OA2\_4800} & 0.0573 & 0.9582 & 0.0980 & 0.0324 & 0.0445 & 0.0742 & 0.0468 & 0.1426 & 140 / 14 \\
 & One-Shot \texttt{Fast-DD-CE\_4800} (5-seed) & \textbf{0.0559$\pm$0.0007} & \textbf{0.9602} & 0.0969$\pm$0.0035 & 0.0300$\pm$0.0019 & 0.0411$\pm$0.0057 & 0.0731$\pm$0.0024 & \textbf{0.0464$\pm$0.0008} & 0.1403 & --- \\
 & $D_1$ + Greedy Top-$n_2$ Distortion & 0.0803 & 0.9179 & 0.1503 & 0.0610 & 0.0820 & 0.1170 & 0.0708 & 0.2194 & 38 / 8 \\
 & $D_1$ + Output Space-Filling (OSFD) & 0.0569 & 0.9587 & 0.0828 & 0.0239 & \textbf{0.0269} & 0.0624 & 0.0530 & \textbf{0.0736} & \textbf{383 / 80} \\
 & $D_1$ + Quantile-$\UD$ ($\alpha = 0, \beta = 0$) & 0.0585 & 0.9564 & 0.1076 & 0.0270 & 0.0312 & 0.0804 & 0.0470 & 0.1312 & 178 / 44 \\
 & $D_1$ + Warped $\hat{f}_1^{-1}(\UD)$ ($0.35, 0.50$) & 0.0569 & 0.9587 & 0.0951 & 0.0269 & 0.0299 & 0.0716 & 0.0487 & 0.1061 & 212 / 52 \\
 & $D_1$ + Warped $\hat{f}_1^{-1}(\UD)$ ($0.65, 0.70$) & 0.0564 & 0.9595 & 0.0833 & 0.0264 & 0.0297 & 0.0632 & 0.0521 & 0.0843 & 258 / 57 \\
 & $D_1$ + Pure Quantile $\hat{f}_1^{-1}(\UD)$ ($1, 0$) & 0.0564 & 0.9595 & \textbf{0.0789} & \textbf{0.0238} & 0.0276 & \textbf{0.0596} & 0.0530 & 0.0737 & 374 / 80 \\
 & 3-Stage ($1{,}600\!\to\!3{,}200\!\to\!4{,}800$) Warped & 0.0562 & 0.9598 & 0.0848 & 0.0287 & 0.0312 & 0.0648 & 0.0518 & 0.0881 & 205 / 51 \\
\midrule
\textit{6,000} & \textit{Ref: One-Shot \texttt{Fast-DD-CE\_6000}} & \textit{0.0516} & \textit{0.9661} & \textit{0.0862} & \textit{0.0270} & \textit{0.0352} & \textit{0.0651} & \textit{0.0431} & \textit{0.1409} & \textit{151 / 29} \\
\bottomrule
\end{tabular}%
}
\end{table*}

\subsection{Sample-size and sampling-fraction sufficiency to reach target \texorpdfstring{$\MSE$ across $20^4$ and $20^5$}{MSE across 20\^4 and 20\^5} spaces}

To answer how many peptides $n^*$---and what percentage $p^* = 100\%\times n^*/20^s$ of the whole sequence space---suffice to achieve a prescribed target $\MSE$, Figure~\ref{fig:mse_curves} and Table~\ref{tab:mse_suff} synthesize full multi-budget learning curves across all $160{,}000$ tetrapeptides ($n \in [400, 16{,}000]$, $0.25\%$--$10.00\%$) and all $3{,}200{,}000$ pentapeptides ($n \in [400, 8{,}000]$, $0.0125\%$--$0.250\%$). Four quantitative laws emerge:

\begin{figure*}[t]
\centering
\resizebox{\textwidth}{!}{%
\begin{tikzpicture}[
  font=\footnotesize,
  callout/.style={fill=white, fill opacity=0.94, text opacity=1, inner sep=1.8pt, rounded corners=1.5pt, font=\scriptsize},
  ptr/.style={-{Stealth[length=1.7mm,width=1.3mm]}, semithick}
]
  \begin{scope}[xshift=0cm]
    \node[font=\small\bfseries] at (3.30, 4.66) {(a) Tetrapeptide $\AP$ ($N = 20^4 = 160{,}000$)};
    \draw[thick] (0,0) rectangle (6.60,4.00);
    \draw[gray!40, dashed] (0,2.41) -- (6.60,2.41);
    \draw[gray!40, dashed] (0,1.63) -- (6.60,1.63);
    \draw[gray!40, dashed] (0,1.17) -- (6.60,1.17);
    \draw[gray!40, dashed] (0,0.81) -- (6.60,0.81);
    \draw[red!55!black, densely dotted, semithick] (0,0.32) -- (6.60,0.32);

    \foreach \y/\lbl in {0.32/0.0030, 0.81/0.0040, 1.17/0.0049, 1.63/0.0064, 2.41/0.0100, 3.61/0.0200} {
      \draw (0,\y) -- (-0.10,\y) node[left, font=\scriptsize] {\lbl};
    }
    \foreach \x/\nlbl/\plbl in {0.00/400/0.25\%, 1.64/1k/0.63\%, 2.88/2k/1.25\%, 4.12/4k/2.50\%, 5.36/8k/5.00\%, 6.60/16k/10.0\%} {
      \draw (\x,0) -- (\x,-0.09) node[below, font=\scriptsize] {\nlbl};
      \draw (\x,4.00) -- (\x,4.08) node[above, font=\scriptsize, text=blue!60!black] {\plbl};
    }
    \node[font=\footnotesize] at (3.30,-0.60) {Sample size $n$ (top axis: $\%$ of $160{,}000$ tetrapeptides)};
    \node[rotate=90, font=\footnotesize] at (-1.50,2.00) {Test $\MSE$ ($\log_{10}$ scale)};

    \draw[violet!80!black, thick, densely dashdotted] (1.64,2.77) -- (2.37,2.63) -- (2.88,2.42) -- (3.61,1.73) -- (4.12,1.32) -- (4.85,0.98) -- (5.36,0.80) -- (6.09,0.62) -- (6.60,0.51);
    \draw[black!55, thick] (0.00,2.92) -- (0.73,2.49) -- (1.24,2.14) -- (1.64,2.00) -- (2.37,1.52) -- (2.88,1.28) -- (3.28,1.12) -- (3.61,0.98) -- (4.12,0.84) -- (4.85,0.69) -- (5.36,0.62);
    \draw[blue!75!black, thick] (0.00,2.83) -- (0.73,2.28) -- (1.24,1.97) -- (1.64,1.78) -- (2.37,1.52) -- (2.88,1.26) -- (3.28,1.02) -- (3.61,0.93) -- (4.12,0.82) -- (4.85,0.64) -- (5.36,0.61);
    \draw[teal!72!black, very thick] (1.24,1.70) -- (1.64,1.50) -- (2.37,1.20) -- (2.88,1.02) -- (3.28,0.89) -- (3.61,0.84) -- (4.12,0.78) -- (4.85,0.63) -- (5.36,0.52);
    \draw[blue!65!black, semithick, dashed] (1.64,3.97) -- (2.37,3.48) -- (2.88,3.01) -- (3.28,2.69) -- (3.61,2.44) -- (4.12,2.08) -- (4.85,1.82) -- (5.36,1.70);
    \draw[orange!85!black, very thick, dashed] (1.24,3.40) -- (1.64,2.99) -- (2.37,2.57) -- (2.88,2.01) -- (3.28,2.00) -- (3.61,1.93) -- (4.12,1.70) -- (4.85,1.61) -- (5.36,1.50);

    \node[callout, text=red!60!black, anchor=west] at (0.12,0.17) {CGMD noise floor $\MSE_\infty \approx 0.0029$};
    \node[callout, text=teal!72!black, align=left, anchor=west] (dwA) at (0.12,0.88) {\textbf{Double Warped:}\\$0.99\%$ ($n^*=1{,}590$)\\at $\MSE \le 0.0049$};
    \draw[ptr, draw=teal!72!black] (dwA.east) -- (2.50,1.16);
    \node[callout, text=orange!85!black, align=right, anchor=east] (otA) at (6.46,3.38) {\textbf{Outer-10\% Tail ($\bm{\hat{f}_1^{-1}}$ vs.\ $\bm{\UD}$):}\\$1.02\%$ ($n^*=1{,}628$) at $0.0100$};
    \draw[ptr, draw=orange!85!black] (4.70,2.96) -- (3.68,1.98);
  \end{scope}

  \begin{scope}[xshift=9.05cm]
    \node[font=\small\bfseries] at (3.30, 4.66) {(b) Pentapeptide $\AP$ ($N = 20^5 = 3{,}200{,}000$)};
    \draw[thick] (0,0) rectangle (6.60,4.00);
    \draw[gray!40, dashed] (0,3.02) -- (6.60,3.02);
    \draw[gray!40, dashed] (0,2.53) -- (6.60,2.53);
    \draw[gray!40, dashed] (0,2.03) -- (6.60,2.03);
    \draw[gray!40, dashed] (0,1.53) -- (6.60,1.53);
    \draw[gray!40, dashed] (0,1.06) -- (6.60,1.06);
    \draw[gray!40, dashed] (0,0.54) -- (6.60,0.54);

    \foreach \y/\lbl in {0.54/0.0010, 1.06/0.0016, 1.53/0.0025, 2.03/0.0040, 2.53/0.0064, 3.02/0.0100, 3.76/0.0200} {
      \draw (0,\y) -- (-0.10,\y) node[left, font=\scriptsize] {\lbl};
    }
    \foreach \x/\nlbl/\plbl in {0.00/400/0.013\%, 1.52/800/0.025\%, 3.05/1.6k/0.050\%, 4.59/3.2k/0.100\%, 6.60/8k/0.250\%} {
      \draw (\x,0) -- (\x,-0.09) node[below, font=\scriptsize] {\nlbl};
      \draw (\x,4.00) -- (\x,4.08) node[above, font=\scriptsize, text=blue!60!black] {\plbl};
    }
    \node[font=\footnotesize] at (3.30,-0.60) {Sample size $n$ (top axis: $\%$ of $3{,}200{,}000$ pentapeptides)};
    \node[rotate=90, font=\footnotesize] at (-1.50,2.00) {Test $\MSE$ ($\log_{10}$ scale)};

    \draw[black!55, thick] (0.00,3.67) -- (1.52,3.23) -- (2.42,2.92) -- (3.05,2.76) -- (3.95,2.37) -- (4.59,2.17) -- (5.47,1.82) -- (6.11,1.59) -- (6.60,1.48);
    \draw[blue!75!black, thick] (0.00,3.58) -- (1.52,3.16) -- (2.42,2.90) -- (3.05,2.67) -- (3.95,2.31) -- (4.59,2.07) -- (5.47,1.76) -- (6.11,1.58) -- (6.60,1.41);
    \draw[teal!72!black, very thick] (1.52,3.00) -- (2.42,2.71) -- (3.05,2.47) -- (3.95,2.18) -- (4.59,2.00) -- (5.47,1.70) -- (6.11,1.54) -- (6.60,1.44);

    \draw[blue!65!black, semithick, dashed] (1.52,2.99) -- (2.42,2.48) -- (3.05,2.86) -- (3.95,2.42) -- (4.59,1.43) -- (5.47,0.81) -- (6.11,1.28) -- (6.60,0.93);
    \draw[orange!85!black, very thick, dashed] (1.52,2.06) -- (2.42,1.74) -- (3.05,1.78) -- (3.95,0.69) -- (4.59,1.31) -- (5.47,0.52) -- (6.11,0.61) -- (6.60,0.36);

    \node[callout, text=teal!72!black, align=right, anchor=east] (gbB) at (6.46,3.52) {\textbf{Global Warped $\bm{\hat{f}_1^{-1}(\UD)}$:}\\$0.094\%$ ($n^*=3{,}021$) at $\MSE \le 0.0040$};
    \draw[ptr, draw=teal!72!black] ([yshift=-1pt]gbB.south) -- (4.54,2.04);
    \node[callout, text=orange!85!black, align=left, anchor=west] (tlB) at (0.14,0.88) {\textbf{Top-0.45\% Tail ($\bm{\hat{f}_1^{-1}}$):}\\$0.059\%$ ($n^*=1{,}893$)\\at $\MSE \le 0.0016$};
    \draw[ptr, draw=orange!85!black] (tlB.east) -- (3.54,1.06);
  \end{scope}

  \begin{scope}[yshift=-1.15cm, xshift=0.10cm, font=\footnotesize]
    \draw[black!55, thick] (0.0, 0.00) -- (0.55, 0.00) node[right, text=black] {KRR + SRS};
    \draw[blue!75!black, thick] (4.8, 0.00) -- (5.35, 0.00) node[right, text=black] {KRR + One-Shot Fast-$\UD$};
    \draw[teal!72!black, very thick] (10.1, 0.00) -- (10.65, 0.00) node[right, text=black] {\textbf{KRR + $\bm{D_1}$-Incl.\ Warped $\bm{\hat{f}_1^{-1}(\UD)}$}};

    \draw[violet!80!black, thick, densely dashdotted] (0.0, -0.44) -- (0.55, -0.44) node[right, text=black] {Pub.\ Transformer (\texttt{GenUD})};
    \draw[blue!65!black, semithick, dashed] (4.8, -0.44) -- (5.35, -0.44) node[right, text=black] {Tail: One-Shot Fast-$\UD$};
    \draw[orange!85!black, very thick, dashed] (10.1, -0.44) -- (10.65, -0.44) node[right, text=black] {\textbf{Tail: $\bm{D_1}$-Incl.\ PureQuant $\bm{\hat{f}_1^{-1}(\UD)}$}};
  \end{scope}
\end{tikzpicture}%
}
\caption{Multi-budget log--log $\MSE$ learning curves as a function of absolute sample size $n$ (bottom axis) and whole-space sampling percentage $p = 100\%\times n/20^s$ (top axis) across (a) all $160{,}000$ tetrapeptides and (b) all $3{,}200{,}000$ pentapeptides under balanced $50\%:50\%$ double sampling ($n_1 = n_2 = n/2$) versus leak-free SRS, one-shot \texttt{Fast-O(1)-DD-CE}, and the published Transformer of \citet{Zhu2026}.}
\label{fig:mse_curves}
\end{figure*}
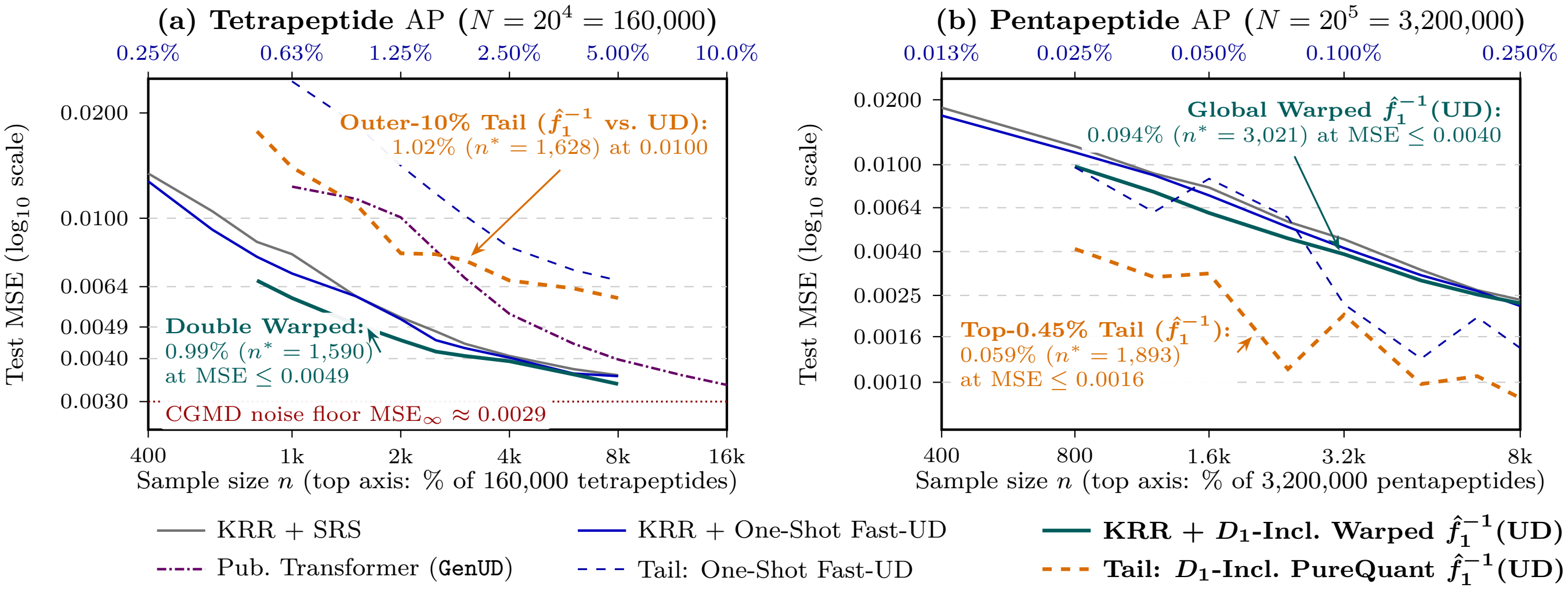

\begin{enumerate}
  \item \textbf{Exact 20-peptide (0.0125\%) identifiability for additive $\bm{\log P}$:} Because $\sum_{a=0}^{19} c_a(x) = s$ constrains amino-acid counts to a $20$-dimensional subspace, solving a $20$-peptide full-rank linear design from the non-test pool recovers $\log P$ across all $10{,}000$ test tetrapeptides with $\MSE = 1.18\times 10^{-31}$ ($\RMSE = 3.43\times 10^{-16}$), whereas black-box sequence models in \citet{Zhu2026} required $n^* = 1{,}301$ ($0.81\%$, Transformer) to reach $\MSE \le 0.050$ and $n^* = 3{,}606$ ($2.25\%$) for $\MSE \le 0.025$ (with RF never reaching $\MSE \le 0.68$ even at $n = 16{,}000$ [$10.0\%$]).
  \item \textbf{Asymptotic power-law scaling and CGMD noise floor ($\bm{R^2_{\mathrm{fit}} = 0.994}$--$\bm{0.999}$):} On tetrapeptide $\AP$ ($\sigma_Y^2 = 0.0627$), Eq.~\eqref{eq:mselaw} yields $\MSE_{\mathrm{SRS}}(n) = 0.00286 + 2.972\,n^{-0.936}$ ($R^2_{\mathrm{fit}} = 0.9971$), $\MSE_{\UD}(n) = 0.00291 + 2.634\,n^{-0.937}$ ($-11.4\%$ prefactor), and $\MSE_{\mathrm{Double}}(n) = 0.00300 + 1.940\,n^{-0.939}$ ($R^2_{\mathrm{fit}} = 0.9973$, \textbf{$-$34.7\% prefactor vs.\ SRS and $-$26.4\% vs.\ one-shot $\bm{\UD}$}), revealing an irreducible finite-box CGMD noise/epistasis floor $\MSE_\infty \approx 0.0029$ ($\RMSE_\infty \approx 0.054$). On pentapeptide $\AP$ ($\sigma_Y^2 = 0.0780$), balanced $50\%:50\%$ Warped $\hat{f}_1^{-1}(\UD)$ accelerates the convergence exponent itself from $\gamma = 0.706$ (SRS) to $\gamma = 0.809$ ($\MSE(n) = 0.00086 + 2.013\,n^{-0.809}$, $R^2_{\mathrm{fit}} = 0.9992$).
  \item \textbf{Substantial simulation savings across global, tail, and cliff $\bm{\MSE}$ targets (Table~\ref{tab:mse_suff}):} On tetrapeptide $\AP$, reaching standard accuracy $\MSE \le 0.0049$ ($\RMSE \le 0.070, R^2 \ge 0.922$) requires $>10\%$ for RF/SVM and $3.03\%$ ($n^* = 4{,}843$) for the published Transformer, $1.47\%$ ($2{,}344$) for KRR+SRS, $1.36\%$ ($2{,}170$) for KRR+$\UD$, and \textbf{under 1\% ($\bm{n^* = 1{,}590}$, 0.994\%) for $\bm{D_1}$-inclusive double sampling} ($32\%$ savings vs.\ SRS; $67\%$ vs.\ published Transformer). Savings are even larger on rare regimes: for tetrapeptide Outer-$10\%$ $\AP$ tail $\MSE \le 0.0100$, double sampling cuts $n^*$ by $55\%$ vs.\ SRS ($1{,}628$ [$1.02\%$] vs.\ $3{,}626$ [$2.27\%$]); for tetrapeptide $\pI\in[4.0,4.5]$ cliff $\MSE \le 0.0400$ ($\RMSE \le 0.200$), double sampling requires only \textbf{1,310 peptides (0.82\%)}---a \textbf{75.3\% reduction} over one-shot $\UD$ ($5{,}301, 3.31\%$) while published RF/SVM fail completely ($>10\%$).
  \item \textbf{Sub-exponential sample-size growth and $\bm{16\times}$--$\bm{42\times}$ percentage collapse from $\bm{20^4}$ to $\bm{20^5}$:} Expanding the universe $20\times$ from $160{,}000$ tetrapeptides to $3{,}200{,}000$ pentapeptides requires virtually the \emph{same} order of absolute simulations: at matched $R^2 = 0.90$ ($\NMSE = 0.10$), $n^*$ moves only $1.26\times$ ($902 \to 1{,}134$) while sampling percentage plunges \textbf{$\bm{15.9\times}$ (0.564\% $\bm{\to}$ 0.0354\%)}; at $R^2 = 0.92$, $n^*$ is $1{,}494$ ($0.934\%$) vs.\ $1{,}526$ ($0.0477\%$, \textbf{$\bm{19.6\times}$ smaller \%}); and at fixed $\MSE \le 0.0040$ ($\RMSE \le 0.0632$), \textbf{less than 0.10\% of pentapeptides ($\bm{n^* = 3{,}021}$, 0.094\%)} suffices under double sampling ($22.7\times$ smaller percentage than tetrapeptides' $2.13\%$). For the ultra-rare top-$0.45\%$ self-assembling pentapeptide tail ($\AP > 2.3$), $\MSE \le 0.0016$ ($\RMSE \le 0.040$) is achieved with just \textbf{1,893 peptides (0.059\%)}, saving \textbf{68.0\%} vs.\ SRS ($5{,}922, 0.185\%$) and \textbf{53.9\%} vs.\ one-shot Fast-$\UD$ ($4{,}108, 0.128\%$).
\end{enumerate}

\begin{table*}[t]
\centering
\caption{Minimum sufficient sample size $n^*$ and whole-space percentage $(p^* = 100\% \times n^*/20^s)$ required to reach prescribed Global and Tail/Cliff $\MSE$ thresholds ($\MSE = \RMSE^2$) across $160{,}000$ tetrapeptides ($s = 4$) and $3{,}200{,}000$ pentapeptides ($s = 5$). Bracketed entries use exact monotone log--log interpolation; $\dagger$ denotes power-law extrapolation ($\le 2.2\,n_{\max}$).}
\label{tab:mse_suff}
\footnotesize
\resizebox{\textwidth}{!}{%
\begin{tabular}{llcccccc}
\toprule
Universe \& Property & Target $\MSE$ ($\RMSE$, $R^2$) & Pub.\ RF & Pub.\ SVM & Pub.\ Transf. & KRR + SRS & KRR + Fast-$\UD$ & KRR + $D_1$-Incl.\ $\hat{f}_1^{-1}(\UD)$ \\
\midrule
Tetra $\log P$ (160k) & Global $\le 10^{-30}$ (exact linear) & $>16{,}000$ ($>10\%$) & $>16{,}000$ ($>10\%$) & $>16{,}000$ ($>10\%$) & \multicolumn{3}{c}{\textbf{20 full-rank peptides (0.0125\%; $\bm{\MSE = 1.2\times 10^{-31}}$)}} \\
Tetra $\log P$ (160k) & Global $\le 0.0250$ ($0.158, 0.997$) & $>16{,}000$ ($>10\%$) & $\le 1{,}000$ ($\le 0.63\%$) & 3,606 (2.25\%) & \multicolumn{3}{c}{\textbf{20 full-rank peptides (0.0125\%)}} \\
\midrule
Tetra $\AP$ (160k) & Global $\le 0.0100$ ($0.100, 0.840$) & $>16{,}000$ ($>10\%$) & 3,777 (2.36\%) & 2,024 (1.26\%) & 642 (0.40\%) & 545 (0.34\%) & \textbf{$\bm{\le}$545 ($\bm{\le}$0.34\%)} \\
Tetra $\AP$ (160k) & Global $\le 0.0064$ ($0.080, 0.898$) & $>16{,}000$ ($>10\%$) & 13,018 (8.14\%) & 3,133 (1.96\%) & 1,360 (0.85\%) & 1,265 (0.79\%) & \textbf{865 (0.54\%)} \\
Tetra $\AP$ (160k) & Global $\le 0.0049$ ($0.070, 0.922$) & $>16{,}000$ ($>10\%$) & 30,267$^\dagger$ (18.9\%) & 4,843 (3.03\%) & 2,344 (1.47\%) & 2,170 (1.36\%) & \textbf{1,590 (0.99\%)} \\
Tetra $\AP$ (160k) & Global $\le 0.0040$ ($0.063, 0.936$) & $>16{,}000$ ($>10\%$) & $>16{,}000$ ($>10\%$) & 7,823 (4.89\%) & 4,341 (2.71\%) & 4,004 (2.50\%) & \textbf{3,415 (2.13\%)} \\
Tetra $\AP$ (160k) & Global $\le 0.0034$ ($0.058, 0.946$) & $>16{,}000$ ($>10\%$) & $>16{,}000$ ($>10\%$) & 14,372 (8.98\%) & 9,856$^\dagger$ (6.16\%) & 9,480$^\dagger$ (5.93\%) & \textbf{7,720 (4.82\%)} \\
Tetra $\AP$ (160k) & Outer-10\% $\le 0.0144$ ($0.120$) & $>16{,}000$ ($>10\%$) & 9,532 (5.96\%) & 3,157 (1.97\%) & 2,129 (1.33\%) & 1,965 (1.23\%) & \textbf{970 (0.61\%)} \\
Tetra $\AP$ (160k) & Outer-10\% $\le 0.0100$ ($0.100$) & $>16{,}000$ ($>10\%$) & $>16{,}000$ ($>10\%$) & 3,570 (2.23\%) & 3,626 (2.27\%) & 3,087 (1.93\%) & \textbf{1,628 (1.02\%)} \\
\midrule
Tetra $\pI$ (160k) & Global $\le 0.1225$ ($0.350, 0.969$) & 22,706$^\dagger$ (14.2\%) & 9,899 (6.19\%) & $\le 1{,}000$ ($\le 0.63\%$) & 1,958 (1.22\%) & 1,679 (1.05\%) & \textbf{1,281 (0.80\%)} \\
Tetra $\pI$ (160k) & Global $\le 0.0900$ ($0.300, 0.977$) & $>16{,}000$ ($>10\%$) & 21,787$^\dagger$ (13.6\%) & $\le 1{,}000$ ($\le 0.63\%$) & 3,136 (1.96\%) & 2,868 (1.79\%) & \textbf{2,199 (1.37\%)} \\
Tetra $\pI$ (160k) & Cliff $[4.0,4.5] \le 0.0900$ ($0.300$) & $>16{,}000$ (worsens) & Degrades $>0.42$ & $\le 1{,}000$ ($\le 0.63\%$) & 6,958 (4.35\%) & 2,030 (1.27\%) & \textbf{962 (0.60\%)} \\
Tetra $\pI$ (160k) & Cliff $[4.0,4.5] \le 0.0400$ ($0.200$) & $>16{,}000$ (worsens) & $>16{,}000$ (worsens) & 2,176 (1.36\%) & $>8{,}000$ ($>5.0\%$) & 5,301 (3.31\%) & \textbf{1,310 (0.82\%)} \\
\midrule
Penta $\AP$ (3.2M) & Global $\le 0.0100$ ($0.100, 0.872$) & --- & --- & --- & 1,060 (0.033\%) & 995 (0.031\%) & \textbf{$\bm{\le}$800 ($\bm{\le}$0.025\%)} \\
Penta $\AP$ (3.2M) & Global $\le 0.0064$ ($0.080, 0.918$) & --- & --- & --- & 2,011 (0.063\%) & 1,847 (0.058\%) & \textbf{1,476 (0.046\%)} \\
Penta $\AP$ (3.2M) & Global $\le 0.0049$ ($0.070, 0.937$) & --- & --- & --- & 2,823 (0.088\%) & 2,583 (0.081\%) & \textbf{2,158 (0.067\%)} \\
Penta $\AP$ (3.2M) & Global $\le 0.0040$ ($0.063, 0.949$) & --- & --- & --- & 3,729 (0.117\%) & 3,352 (0.105\%) & \textbf{2,990--3,021 (0.094\%)} \\
Penta $\AP$ (3.2M) & Global $\le 0.0030$ ($0.055, 0.962$) & --- & --- & --- & 5,415 (0.169\%) & 5,030 (0.157\%) & \textbf{4,634 (0.145\%)} \\
Penta $\AP$ (3.2M) & Global $\le 0.0025$ ($0.050, 0.968$) & --- & --- & --- & 7,185 (0.225\%) & 6,794 (0.212\%) & \textbf{6,546 (0.205\%)} \\
Penta $\AP$ (3.2M) & Outer-10\% $\le 0.0064$ ($0.080$) & --- & --- & --- & 4,438 (0.139\%) & 3,873 (0.121\%) & \textbf{2,603 (0.081\%)} \\
Penta $\AP$ (3.2M) & Top-0.45\% ($>2.3$) $\le 0.0025$ ($0.050$) & --- & --- & --- & 3,633 (0.114\%) & 3,114 (0.097\%) & \textbf{1,384 (0.043\%)} \\
Penta $\AP$ (3.2M) & Top-0.45\% ($>2.3$) $\le 0.0016$ ($0.040$) & --- & --- & --- & 5,922 (0.185\%) & 4,108 (0.128\%) & \textbf{1,893 (0.059\%)} \\
Penta $\AP$ (3.2M) & Top-0.45\% ($>2.3$) $\le 0.0010$ ($0.032$) & --- & --- & --- & 9,302$^\dagger$ (0.291\%) & $>8{,}000$ ($>0.25\%$) & \textbf{4,343 (0.136\%)} \\
\bottomrule
\end{tabular}%
}
\end{table*}

\subsection{Full-universe peptide cluster structure and comparison against sampling designs}

Applying multi-start exact $k$-means++ across all $160{,}000$ canonical tetrapeptides ($3\mathrm{D}$ standardized $(\AP, \log P, \pI)$) and all $3{,}200{,}000$ canonical pentapeptides ($4\mathrm{D}$ standardized $(\AP, \log P_{\mathrm{WW}}, Q_{\mathrm{net}}, \mathrm{Arom})$) exposes distinct, chemically interpretable regimes and clarifies how input-uniform versus response-warped designs operate at the cluster level (Figure~\ref{fig:cluster_compare}, Tables~\ref{tab:cluster_profiles} and~\ref{tab:cluster_sampling}):

\begin{figure*}[t]
\centering
\includegraphics[width=\textwidth]{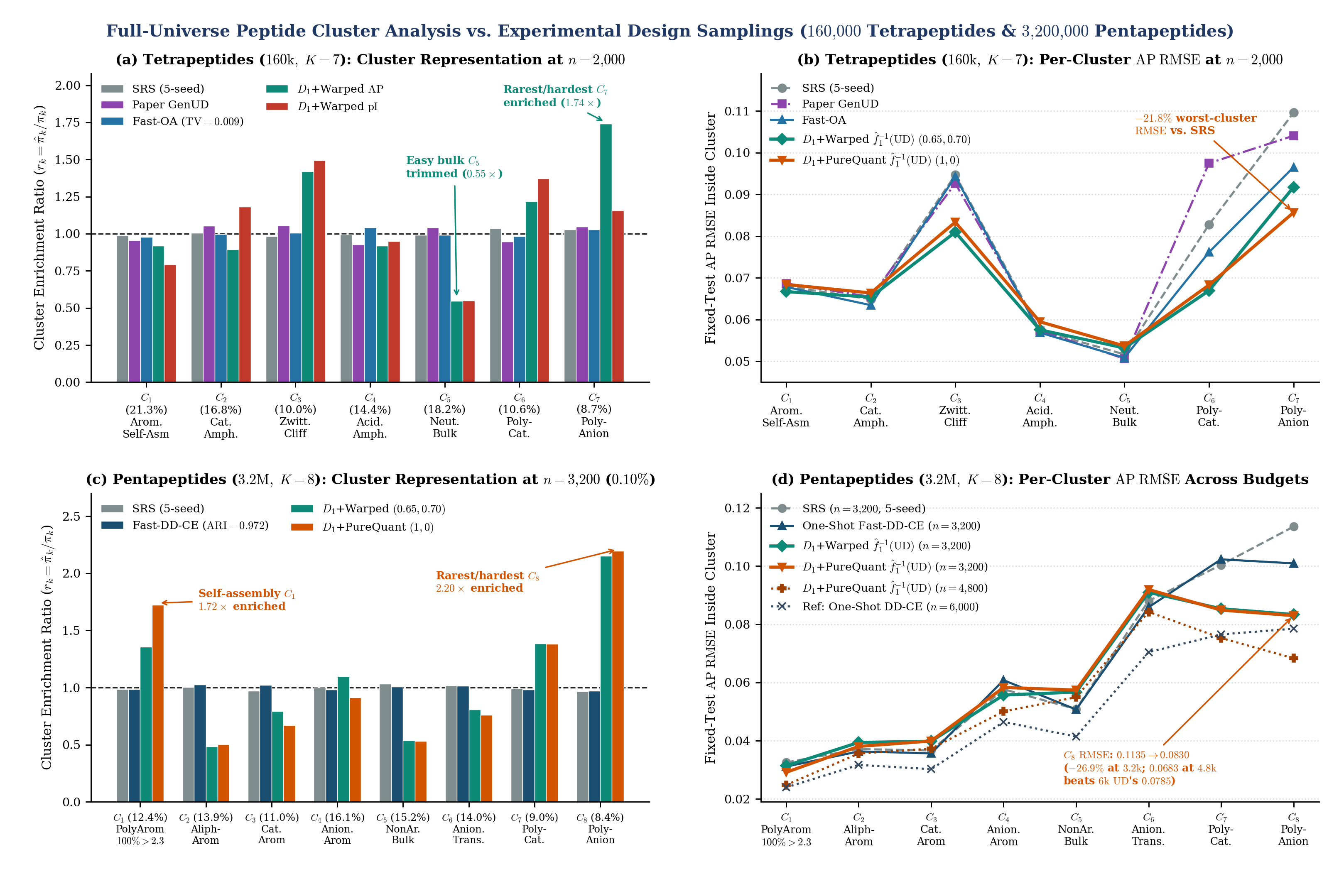}
\caption{Full-universe peptide cluster analysis compared against experimental design samplings across $160{,}000$ tetrapeptides ($K = 7$) and $3{,}200{,}000$ pentapeptides ($K = 8$). (a) Tetrapeptide cluster enrichment ratios ($r_k = \hat{\pi}_k / \pi_k$) at $n = 2{,}000$: one-shot \texttt{Fast-OA} tracks true population shares ($\TV = 0.0088$), whereas $D_1$-inclusive $\hat{f}_1^{-1}(\UD)$ trims flat neutral bulk ($C_5$: $0.55\times$) and enriches hard/rare clusters ($C_7$: $1.74\times$ Warped, $1.86\times$ PureQuant; $C_3$ cliff: $1.42\times$--$1.60\times$). (b) Fixed-test per-cluster tetrapeptide $\AP$ $\RMSE$ at $n = 2{,}000$, cutting worst-cluster $C_7$ $\RMSE$ by $21.8\%$ vs.\ SRS ($0.1096 \to 0.0857$ PureQuant; $0.0917$ Warped). (c) Pentapeptide ($3.2\times 10^6$) cluster enrichment at $n = 3{,}200$ ($0.100\%$): double sampling simultaneously enriches the poly-aromatic self-assembly cluster $C_1$ ($1.36\times$--$1.72\times$, containing $100.0\%$ of $\AP > 2.3$) and rarest hydrophilic cluster $C_8$ ($2.15\times$--$2.20\times$). (d) Per-cluster pentapeptide $\AP$ $\RMSE$ across budgets, reducing $C_8$ $\RMSE$ by $26.9\%$ at $n = 3{,}200$ ($0.1135 \to 0.0830$) and reaching $0.0683$ at $n = 4{,}800$---outperforming a $6{,}000$-sample one-shot $\UD$ ($0.0785$) with $20\%$ fewer simulations.}
\label{fig:cluster_compare}
\end{figure*}

\begin{enumerate}
  \item \textbf{Biophysical taxonomy and extreme localization of rare functional tails (Table~\ref{tab:cluster_profiles}):} On tetrapeptides, $K = 7$ provides the sharpest Davies--Bouldin drop ($1.0205 \to 0.9563$, $R^2_{\mathrm{var}} = 77.14\%$, $\CH = 89{,}972.5$, $\Sil = 0.3200$). Aromatic hydrophobic self-assemblers ($C_1$, $21.29\%$, medoid \texttt{MPYY}, enriched $1.9\times$--$2.5\times$ in W/F/Y) capture \textbf{99.3\% of all $\bm{\AP > 2.3}$ sequences}, whereas the rarest polyanionic non-aggregator cluster ($C_7$, $8.70\%$, medoid \texttt{NEQG}, E $4.0\times$/D $3.6\times$) and zwitterionic salt-bridged amphiphiles ($C_3$, $10.00\%$, medoid \texttt{SMER}) jointly capture \textbf{99.4\% of the $\bm{\pI\in[4.0,4.5]}$ cliff} ($51.3\%$ and $48.1\%$, respectively). Across all $3{,}200{,}000$ pentapeptides, $K = 8$ achieves the \textbf{global maximum Silhouette (0.3947)} across $K\in\{4,\dots,12\}$ ($R^2_{\mathrm{var}} = 76.59\%$, $\CH = 1{,}495{,}459.3$, $\DB = 1.0296$). Strikingly, poly-aromatic $C_1$ ($12.38\%$, medoid \texttt{YVFSH}, mean $2.23$ aromatic residues) captures \textbf{100.0\% of all 14,390 high-aggregation ($\bm{\AP > 2.3}$, top-0.45\%) pentapeptides}, while rarest polyanionic $C_8$ ($8.41\%$, medoid \texttt{ADDMH}, $\log P = -7.23$) and polycationic $C_7$ ($9.00\%$, medoid \texttt{HAGAK}) absorb $66.9\%$ and $26.7\%$ of the bottom-$5\%$ $\AP$ tail and drive the highest surrogate error ($2.1\times$--$3.5\times$ worse than $C_1$ and $C_5$).
  \item \textbf{Superior proportional representation and unsupervised cluster recovery by Fast-$\bm{\UD}$ (Table~\ref{tab:cluster_sampling}):} For unsupervised landscape discovery, one-shot algebraic and categorical $\UD$s preserve true population cluster proportions far more faithfully than SRS or \texttt{Paper\_GenUD}. On tetrapeptides at $n = 2{,}000$ ($1.25\%$), \texttt{Fast-OA} reduces Total Variation to $\TV = 0.0088$ ($2.7\times$ lower than 5-seed SRS's $0.0235$ and $3.0\times$ lower than \texttt{Paper\_GenUD}'s $0.0261$), raising de novo sample-only clustering $\ARI$ to $0.914$ vs.\ $0.870$ (SRS) and $0.821$ (\texttt{Paper\_GenUD}). At $n = 3{,}000$ ($1.88\%$), \texttt{Fast-OA} attains $\TV = 0.0077$ and $\ARI = 0.968$---virtually matching the $16{,}000$-sample \texttt{Paper\_GenUD} reference ($10.0\%$, $\TV = 0.0057$, $\ARI = 0.978$) with \textbf{$\bm{5.3\times}$ fewer peptides}. On $3.2\times 10^6$ pentapeptides, just $n_1 = 1{,}600$ ($0.050\%$) \texttt{Fast-O(1)-DD-CE} samples already recover the full $3.2\mathrm{M}$ partition with $\TV = 0.0132$ and $\ARI = 0.960$, rising to $\TV = 0.0090$ and \textbf{$\bm{\ARI = 0.972}$} at $n = 3{,}200$ ($0.100\%$, \texttt{Fast-DD-CE\_3200}), with $\ARI = 0.958$ (\texttt{Fast-OA2\_4800}) at $n = 4{,}800$ and $\TV = 0.0092$, $\ARI = 0.964$ at $n = 6{,}000$.
  \item \textbf{Automatic hard-cluster enrichment and minimax $\bm{\RMSE}$ reduction by $\bm{D_1}$-inclusive $\bm{\hat{f}_1^{-1}(\UD)}$:} Without ever observing cluster labels, response-warped double sampling automatically redirects Stage-2 simulations away from flat, easily predicted bulk clusters (tetrapeptide $C_5$: $0.42\times$--$0.55\times$; pentapeptide $C_2, C_5$: $0.36\times$--$0.54\times$) into the hardest rare regimes. On tetrapeptides at $n = 2{,}000$, $D_1$-inclusive $\AP$ double sampling lifts normalized cluster entropy to $H_{\mathrm{norm}} = 0.9910$, enriches $C_7$ by $1.74\times$--$1.86\times$ and $C_3$ by $1.24\times$--$1.42\times$, and cuts worst-cluster $\AP$ $\RMSE$ ($C_7$) from $0.1096$ (SRS) and $0.1041$ (\texttt{Paper\_GenUD}) to \textbf{0.0857--0.0917 ($-$21.8\% vs.\ SRS)} and macro-cluster $\RMSE$ from $0.0756 \to 0.0684$--$0.0685$, matching $n = 3{,}000$ SRS ($0.0884$ worst / $0.0688$ macro) with $33\%$ fewer simulations. At $n = 3{,}000$, it cuts worst-cluster $\AP$ $\RMSE$ further to \textbf{0.0755--0.0778} ($-15.2\%$ vs.\ \texttt{Paper\_GenUD\_3000}). For tetrapeptide $\pI$, double sampling enriches $C_2$ ($1.18\times$--$1.22\times$), $C_3$ ($1.42\times$--$1.63\times$), and $C_6$ ($1.40\times$--$1.68\times$), reducing worst-cluster $\pI$ $\RMSE$ ($C_2$) from $0.5131 \to 0.4449$ at $n = 2{,}000$ and $0.4561 \to 0.3924$ ($-14.0\%$) at $n = 3{,}000$ while shrinking worst-cluster 1-NN cover radius from $0.135 \to 0.115$. On $3.2\times 10^6$ pentapeptides at $n = 3{,}200$ ($0.100\%$), double sampling simultaneously enriches \emph{both} self-assembly $C_1$ ($1.36\times$--$1.72\times$) and non-aggregator $C_8$ ($2.15\times$--$2.20\times$) plus $C_7$ ($1.38\times$), cutting worst-cluster 1-NN cover radius by $16.1\%$ ($0.134 \to 0.112$), slashing $C_8$ $\RMSE$ by \textbf{26.9\% vs.\ SRS} ($0.1135 \to 0.0830$), reducing overall worst-cluster $\RMSE$ by \textbf{19.8\%} ($0.1135 \to 0.0910$), and lowering $C_1$ self-assembly $\RMSE$ by $10.4\%$ ($0.0326 \to 0.0292$). At $n = 4{,}800$, double sampling reaches $C_8$ $\RMSE$ $= \mathbf{0.0683}$ and worst cover radius $= \mathbf{0.096}$---beating even the $6{,}000$-sample one-shot $\UD$ reference ($0.0785$ and $0.100$) with $20\%$ fewer simulations.
  \item \textbf{Resolving the unsupervised--supervised trade-off via $\bm{D_1}$ retention and design-based Horvitz--Thompson reweighting:} Because double sampling intentionally shifts cluster proportions ($\TV = 0.13$--$0.24$), naive unweighted $k$-means on the combined sample $D_1 \cup D_2$ drops $\ARI$ to $0.48$--$0.59$. Applying implementable, design-based 1D quantile-fiber Horvitz--Thompson weights ($w_i \propto |Q_b|/|D\cap Q_b|$, requiring zero oracle cluster labels) yields a consistent partial recovery on Warped double sampling (e.g., $\ARI_{\mathrm{HT}}$ rises from $0.541 \to 0.590$ on tetrapeptide $\AP$ at $n = 2{,}000$, $0.578 \to 0.626$ on tetrapeptide $\pI$, and $0.513 \to 0.563$ / $0.552 \to 0.590$ on pentapeptide $\AP$ at $n = 3{,}200$ / $4{,}800$), but does not fully undo multi-property distortion along orthogonal coordinates ($\log P, \pI, Q_{\mathrm{net}}, \mathrm{Arom}$). Consequently, the cleanest resolution is architectural: because our water-filling framework retains $100\%$ of Stage-1 $D_1$ verbatim inside $D = D_1 \cup D_2$, practitioners obtain \emph{both} objectives from a single simulation campaign---unbiased full-space cluster discovery from $D_1$ alone ($\ARI = 0.960$, $\TV = 0.0132$ on $3.2\mathrm{M}$ pentapeptides) and minimax supervised accuracy from $D_1 \cup D_2$.
\end{enumerate}

\begin{table*}[t]
\centering
\caption{Reconciled quantitative comparison of full-universe clusters against experimental design samplings across $160{,}000$ tetrapeptides ($K = 7$, Stage-1 $D_1$: \texttt{GenUD}, $n_1 = 1{,}000$) and $3{,}200{,}000$ pentapeptides ($K = 8$, Stage-1 $D_1$: \texttt{Fast-DD-CE}, $n_1 = 1{,}600$). All double-sampling designs match Tables~\ref{tab:tetra_ap}--\ref{tab:penta_ap} identically (Panel~A's 7th row at each budget reports the top-performing $\pI$-targeted variant from Table~\ref{tab:tetra_pi}: Warped at $n = 2{,}000$, PureQuant at $n = 3{,}000$). To compute exact cluster counts and de novo $\ARI$ on a single concrete design, one-shot \texttt{Fast-DD-CE} is evaluated on seed~2026 (rather than the 5-seed means in Tables~\ref{tab:tetra_ap}--\ref{tab:penta_ap}), and tetrapeptide \texttt{Fast-OA} uses the unpermuted Strength-2 algebraic coset array without the 2\,ms $\MD$ permutation polish ($\Delta\RMSE \le 0.0009$). $\TV$: Total Variation; $H_{\mathrm{norm}}$: normalized entropy; $r[C_1/C_5/C_K]$: enrichment ratios for self-assembly, flat bulk ($C_5$), and rarest non-aggregator cluster; $\ARI_{\mathrm{U}}/\ARI_{\mathrm{HT}}$: unweighted and design-based quantile-fiber Horvitz--Thompson de novo clustering $\ARI$ ($w_i = 1$ for uniform designs); $\Cov(W)$: worst-cluster 1-NN cover radius.}
\label{tab:cluster_sampling}
\footnotesize
\resizebox{\textwidth}{!}{%
\begin{tabular}{rlccccccccc}
\toprule
Budget $n$ & Sampling Method & $\TV$ ($\downarrow$) & $H_{\mathrm{norm}}$ & $r[C_1 / C_5 / C_K]$ & $\ARI_{\mathrm{U}} / \ARI_{\mathrm{HT}}$ & $\Cov(W)$ & Global / Macro $\RMSE$ & Worst-Cluster $\RMSE$ & $\pI$ or $C_1/C_8$ $\RMSE$ \\
\midrule
\multicolumn{10}{l}{\textit{Panel A: Tetrapeptides ($N = 160{,}000$, $K = 7$ clusters; final column reports $\pI$ Global / Worst $C_2$ $\RMSE$)}} \\
1,000 & Stage-1 \texttt{Paper\_GenUD\_1000} & 0.0473 & 0.9683 & 0.92 / 1.02 / 0.92 & 0.826 / 0.826 & 0.217 & 0.0881 / 0.0913 & 0.1461 ($C_7$) & 0.4457 / 0.6488 \\
\midrule
\multirow{7}{*}{2,000} & \texttt{SRS\_2000} (5-seed, $1.25\%$) & 0.0235 & 0.9765 & 0.99 / 0.99 / 1.03 & 0.870 / 0.870 & 0.149 & 0.0727 / 0.0756 & 0.1096 ($C_7$) & 0.3477 / 0.5131 \\
 & \texttt{Paper\_GenUD\_2000} & 0.0261 & 0.9767 & 0.95 / 1.04 / 1.05 & 0.821 / 0.821 & 0.160 & 0.0738 / 0.0761 & 0.1041 ($C_7$) & 0.3462 / 0.4900 \\
 & \texttt{Fast-OA\_2000} & \textbf{0.0088} & 0.9774 & 0.98 / 0.99 / 1.03 & \textbf{0.914 / 0.914} & 0.152 & 0.0697 / 0.0715 & 0.0965 ($C_7$) & 0.3309 / 0.4845 \\
 & \texttt{Fast-DD-CE\_2000} & 0.0112 & 0.9761 & 1.03 / 0.99 / 1.02 & 0.884 / 0.884 & 0.148 & 0.0709 / 0.0735 & 0.1044 ($C_7$) & 0.3411 / 0.5015 \\
 & $D_1$ + Warped $\AP$ ($0.65, 0.70$) & 0.1296 & \textbf{0.9910} & 0.92 / 0.55 / \textbf{1.74} & 0.541 / 0.590 & 0.152 & \textbf{0.0669} / 0.0685 & 0.0917 ($C_7$) & 0.3192 / 0.4827 \\
 & $D_1$ + PureQuant $\AP$ ($1, 0$) & 0.1327 & 0.9803 & 1.09 / 0.55 / \textbf{1.86} & 0.480 / 0.528 & 0.157 & 0.0676 / \textbf{0.0684} & \textbf{0.0857} ($C_7$) & 0.3293 / 0.5184 \\
 & $D_1$ + Warped $\pI$ ($0.65, 0.70$) & 0.1331 & 0.9864 & 0.79 / 0.55 / 1.16 & 0.578 / 0.626 & \textbf{0.136} & 0.0685 / 0.0714 & 0.1059 ($C_7$) & \textbf{0.3101 / 0.4449} \\
\midrule
\multirow{7}{*}{3,000} & \texttt{SRS\_3000} (5-seed, $1.88\%$) & 0.0203 & 0.9741 & 1.02 / 1.00 / 1.01 & 0.860 / 0.860 & 0.131 & 0.0667 / 0.0688 & 0.0884 ($C_7$) & 0.3049 / 0.4561 \\
 & \texttt{Paper\_GenUD\_3000} & 0.0163 & 0.9754 & 0.98 / 1.04 / 1.03 & 0.713 / 0.713 & 0.135 & 0.0666 / 0.0687 & 0.0890 ($C_7$) & 0.3070 / 0.4371 \\
 & \texttt{Fast-OA\_3000} & 0.0077 & 0.9749 & 1.01 / 0.99 / 1.02 & \textbf{0.968 / 0.968} & 0.129 & 0.0651 / 0.0669 & 0.0828 ($C_7$) & 0.2901 / 0.4350 \\
 & \texttt{Fast-DD-CE\_3000} & \textbf{0.0067} & 0.9755 & 1.01 / 0.98 / 0.98 & 0.761 / 0.761 & 0.126 & 0.0648 / 0.0665 & 0.0838 ($C_7$) & 0.2947 / 0.4362 \\
 & $D_1$ + Warped $\AP$ ($0.65, 0.70$) & 0.1473 & \textbf{0.9841} & 0.93 / 0.42 / \textbf{1.88} & 0.533 / 0.587 & 0.127 & 0.0638 / 0.0647 & 0.0778 ($C_7$) & 0.2872 / 0.4398 \\
 & $D_1$ + PureQuant $\AP$ ($1, 0$) & 0.1590 & 0.9746 & 1.10 / 0.42 / \textbf{1.97} & 0.487 / 0.610 & 0.127 & \textbf{0.0636 / 0.0641} & \textbf{0.0755} ($C_3$) & 0.2901 / 0.4475 \\
 & $D_1$ + PureQuant $\pI$ ($1, 0$) & 0.1599 & 0.9781 & 0.77 / 0.42 / 1.16 & 0.593 / 0.537 & \textbf{0.115} & 0.0634 / 0.0650 & 0.0828 ($C_7$) & \textbf{0.2758 / 0.3924} \\
\midrule
\multicolumn{10}{l}{\textit{Panel B: Pentapeptides ($N = 3{,}200{,}000$, $K = 8$ clusters; final column reports $C_1$ Self-Assembly / $C_8$ Non-Aggregator $\AP$ $\RMSE$)}} \\
1,600 & Stage-1 \texttt{Fast-DD-CE\_1600} ($0.05\%$) & 0.0132 & 0.9888 & 1.03 / 1.03 / 0.97 & 0.960 / 0.960 & 0.187 & 0.0845 / 0.0813 & 0.1491 ($C_8$) & 0.0445 / 0.1491 \\
\midrule
\multirow{5}{*}{3,200} & \texttt{SRS\_3200} (5-seed, $0.10\%$) & 0.0206 & 0.9869 & 0.99 / 1.03 / 0.97 & 0.889 / 0.889 & 0.133 & 0.0670 / 0.0646 & 0.1135 ($C_8$) & 0.0326 / 0.1135 \\
 & One-Shot \texttt{Fast-OA2\_3200} & 0.0148 & 0.9881 & 0.97 / 1.01 / 0.94 & 0.828 / 0.828 & 0.133 & 0.0664 / 0.0637 & 0.1066 ($C_8$) & 0.0342 / 0.1066 \\
 & One-Shot \texttt{Fast-DD-CE\_3200} & \textbf{0.0090} & 0.9882 & 0.98 / 1.01 / 0.97 & \textbf{0.972 / 0.972} & 0.128 & 0.0653 / 0.0630 & 0.1023 ($C_7$) & 0.0321 / 0.1011 \\
 & $D_1$ + Warped $\hat{f}_1^{-1}(\UD)$ ($0.65, 0.70$) & 0.1913 & 0.9719 & 1.36 / 0.54 / 2.15 & 0.513 / 0.563 & \textbf{0.112} & \textbf{0.0625} / 0.0604 & \textbf{0.0910} ($C_6$) & 0.0315 / 0.0882 \\
 & $D_1$ + PureQuant $\hat{f}_1^{-1}(\UD)$ ($1, 0$) & 0.2242 & 0.9629 & \textbf{1.72} / 0.53 / \textbf{2.20} & 0.508 / 0.543 & 0.113 & 0.0628 / \textbf{0.0603} & 0.0919 ($C_6$) & \textbf{0.0292 / 0.0830} \\
\midrule
\multirow{5}{*}{4,800} & \texttt{SRS\_4800} (5-seed, $0.15\%$) & 0.0161 & 0.9894 & 1.04 / 0.98 / 0.99 & 0.951 / 0.951 & 0.108 & 0.0570 / 0.0551 & 0.0891 ($C_8$) & 0.0265 / 0.0891 \\
 & One-Shot \texttt{Fast-OA2\_4800} & 0.0165 & 0.9880 & 0.99 / 1.00 / 0.95 & \textbf{0.958 / 0.958} & 0.114 & 0.0573 / 0.0551 & 0.0901 ($C_7$) & 0.0279 / 0.0890 \\
 & One-Shot \texttt{Fast-DD-CE\_4800} & \textbf{0.0113} & 0.9889 & 1.03 / 1.02 / 0.97 & 0.755 / 0.755 & 0.108 & \textbf{0.0548 / 0.0532} & 0.0838 ($C_8$) & 0.0257 / 0.0838 \\
 & $D_1$ + Warped $\hat{f}_1^{-1}(\UD)$ ($0.65, 0.70$) & 0.2304 & 0.9534 & 1.41 / 0.37 / 2.22 & 0.552 / 0.590 & \textbf{0.096} & 0.0562 / 0.0542 & \textbf{0.0824} ($C_6$) & 0.0266 / 0.0726 \\
 & $D_1$ + PureQuant $\hat{f}_1^{-1}(\UD)$ ($1, 0$) & 0.2437 & 0.9479 & \textbf{1.79} / 0.36 / \textbf{2.25} & 0.504 / 0.454 & \textbf{0.096} & 0.0563 / 0.0538 & 0.0843 ($C_6$) & \textbf{0.0248 / 0.0683} \\
\midrule
\textit{6,000} & \textit{Ref: \texttt{Fast-DD-CE\_6000} ($0.19\%$)} & \textit{0.0092} & \textit{0.9892} & \textit{1.00 / 0.97 / 0.97} & \textit{0.964 / 0.964} & \textit{0.100} & \textit{0.0516 / 0.0499} & \textit{0.0785 ($C_8$)} & \textit{0.0237 / 0.0785} \\
\bottomrule
\end{tabular}%
}
\end{table*}

\section{Conclusion}

In this study, we advanced the uniform-design--embedded AI paradigm of \citet{Yan2025} and \citet{Zhu2026} from one-shot tetrapeptide sampling into a unified, theoretically grounded, and computationally scalable framework spanning the complete $160{,}000$-tetrapeptide ($20^4$) and complete $3{,}200{,}000$-pentapeptide ($20^5$) universes. By establishing an explicit mathematical framework and asymptotic weighted-$\MSE$ optimality theorem (Section~2.2, Theorem~\ref{thm:optimality}), resolving the $O(n^2 s)$ scalability and duplicate-collision bottlenecks of conventional iterative $\UD$ construction, and introducing $D_1$-inclusive Warped-Quantile $\hat{f}_1^{-1}(\UD)$ double sampling, our work delivers six principal conclusions for data-driven peptide discovery:

\begin{enumerate}
  \item \textbf{Unaliased categorical uniformity is essential at $\bm{s \ge 5}$:} Simply stacking Strength-2 $\OA(400)$ cosets along a linear shift subspace induced 3-way projection aliasing ($\mathrm{Max3D} = 9.50$), degrading $n = 3{,}200$ pentapeptide $\RMSE$ from $0.0664$ to $0.0751$. Unaliasing the 3D shift traversal reduced $\mathrm{Max3D}$ to $0.75$--$1.50$, while our $[5,3,3]$ MDS Strength-3 $\OA(n,5,20,3)$ linear code ($<26$\,ms) and $O(1)$-per-swap \texttt{Fast-O(1)-DD-CE} ($<47$\,ms) eliminated 3-way aliasing and duplicates altogether---achieving up to $5.5\times$ lower categorical discrepancy than \texttt{GenUD} at $s = 4$ and $3.7\times$ lower discrepancy than SRS at $s = 5$.
  \item \textbf{Quantile-fiber Jacobian warping prevents discrete preimage micro-fiber collapse:} Across both $20^4$ and $20^5$ universes, replacing equal-width response bins with $B = 50$ equal-cardinality quantile fibers paired with Winsorized interior spans $\Delta\hat{y}_b$ (the exact discrete Radon--Nikodym Jacobian of $\hat{f}_1^{-1}$) and cross-fiber RKHS repulsion transforms inverse-response $\hat{f}_1^{-1}(\UD)$ into a consistent Pareto improvement over one-shot $\UD$, SRS, greedy active-learning distortion, and pure output space-filling (\texttt{OSFD}).
  \item \textbf{Water-filling $\bm{D_1}$ retention guarantees zero wasted simulations and sharp tail/cliff gains:} Conditioning Stage-2 quotas on $c_b^{(1)} = |D_1\cap Q_b|$ retains $100\%$ of Stage-1 runs verbatim inside $D = D_1 \cup D_2$, matching one-shot \texttt{GenUD\_3000} globally on tetrapeptide $\AP$ at $n = 2{,}000$ ($33\%$ simulation savings; $0.0660 \pm 0.0006$ with \texttt{Fast-DD-CE} Stage-1), slashing tetrapeptide $\pI \in [4.0, 4.5]$ cliff $\RMSE$ by $61\%$--$73\%$, and lowering pentapeptide top-$0.45\%$ ($\AP > 2.3$) self-assembly tail $\RMSE$ by $38.8\%$ vs.\ 5-seed $\UD$ at $n = 3{,}200$ ($0.0308$ vs.\ $0.0503$; $-30.6\%$ vs.\ seed-2026 $0.0444$) and $32.8\%$ at $n = 4{,}800$ ($0.0276$ vs.\ $0.0411$; $-41.4\%$ vs.\ seed-2026 $0.0471$)---surpassing a $6{,}000$-sample one-shot $\UD$ ($0.0352$) with $47\%$ fewer simulations.
  \item \textbf{Balanced batch allocation ($\bm{n_2 \le n_1}$) optimizes the global--tail trade-off:} Both tetrapeptide ($1{,}000 + 1{,}000$) and pentapeptide ($1{,}600 + 1{,}600$) benchmarks, together with continuous $50\%:50\%$ learning curves up to $n = 8{,}000$, achieve peak simultaneous global and tail improvements at $(\alpha,\beta) \approx (0.65, 0.70)$ for noisy $\AP$ and $\alpha \in [0.65, 1.0]$ for cliff- or tail-critical objectives; when $n_2 > n_1$ (e.g.\ $n = 4{,}800$), refitting in a 3-stage loop ($1{,}600 \to 3{,}200 \to 4{,}800$) keeps global accuracy within $0.4$ SD of 5-seed one-shot $\UD$ while preserving large tail gains.
  \item \textbf{Polynomial sufficiency ($\bm{n^* \propto \mathrm{poly}(s)}$) drives exponential sampling-fraction collapse ($\bm{p^* \propto 20^{-s}}$):} Because short-peptide properties are dominated by residue composition and low-order positional epistasis, reaching high accuracy requires $<1\%$ of tetrapeptides ($n^* = 1{,}590$, $0.99\%$ for $\AP$ $\MSE \le 0.0049$; $n^* = 1{,}310$, $0.82\%$ for $\pI$-cliff $\MSE \le 0.040$) and $<0.1\%$ of pentapeptides ($n^* = 3{,}021$, $0.094\%$ for $\AP$ $\MSE \le 0.0040$; $n^* = 1{,}893$, $0.059\%$ for top-$0.45\%$ tail $\MSE \le 0.0016$), cutting required simulation budgets by $25\%$--$75\%$ relative to SRS and one-shot $\UD$.
  \item \textbf{Exploration--prediction duality is resolved architecturally by retaining $\bm{D_1}$:} Full-universe clustering ($K = 7$ tetra; $K = 8$ penta, where poly-aromatic $C_1$ captures $100.0\%$ of all $14{,}390$ $\AP > 2.3$ sequences) demonstrates that one-shot Fast-$\UD$ accurately recovers population cluster proportions ($\TV < 0.01$, $\ARI = 0.960$--$0.972$), whereas $D_1$-inclusive $\hat{f}_1^{-1}(\UD)$ trims flat bulk ($0.36\times$--$0.55\times$) and enriches extreme clusters ($1.4\times$--$2.25\times$), reducing worst-cluster $\RMSE$ by $15.2\%$--$26.9\%$. Retaining $100\%$ of $D_1$ verbatim inside $D = D_1 \cup D_2$ lets a single simulation campaign deliver both unbiased cluster discovery (on $D_1$) and minimax predictive accuracy (on $D_1 \cup D_2$).
\end{enumerate}

Taken together, this work provides theoretical guarantees, sub-50\,ms collision-free design generators, and quantitative sample-size budgets that substantially lower the computational and experimental barrier to peptide engineering. Just as \citet{Zhu2026} established one-shot uniform design as a foundational training strategy for tetrapeptides, the $D_1$-inclusive inverse-response double-sampling paradigm presented here offers a general, reusable blueprint for AI-guided discovery of self-assembling hydrogels, antimicrobial peptides, drug-delivery carriers, catalytic oligopeptides, and bio-electronic materials across exponentially expanding sequence spaces.

\section{Discussion}

\noindent\textbf{Why combining response stratification with input space-filling outperforms single-criterion heuristics:}
Our controlled two-stage ablation experiments illuminate why neither pure active-learning exploitation nor pure output stratification alone is optimal in combinatorial peptide spaces. Selecting Stage-2 sequences greedily by highest local distortion (\texttt{Greedy Top-$n_2$ Distortion}) catastrophically degrades global accuracy across every task ($0.0794$ on tetrapeptide $\AP$, $0.4147$ on $\pI$, $0.0810$ on pentapeptide $\AP$) because greedy selection packs hundreds of nearly identical sequences into isolated high-gradient pockets while neglecting the rest of the sequence graph. Conversely, pure \texttt{Output Space-Filling (OSFD)} ($\alpha = 1, \beta = 0, \gamma_{\DD} = 0$) is a strong competitor in extreme tails, yet omitting categorical $\DD$ repulsion and distortion weighting sacrifices global accuracy ($0.0638$ vs.\ $0.0625$ on pentapeptides at $n = 3{,}200$) and high-tail tetrapeptide $\AP$ accuracy ($0.0925$ vs.\ $0.0845$). Theorem~\ref{thm:optimality} explains this synergy: minimizing weighted integrated excess $\MSE$ requires simultaneously matching the optimal fiber-level sampling density $\widetilde{W}_b^*$ (via Winsorized quantile Jacobians and local distortion) and maximizing within-fiber space-filling spread (via RKHS repulsion and $O(1)$ categorical $\DD$).

\noindent\textbf{Trade-offs between global bulk precision, extreme-tail fidelity, and unsupervised clustering:}
Two subtle design trade-offs merit practical guidance. First, on $3.2\times 10^6$ pentapeptides at $n = 4{,}800$, our 3-stage sequential run ($0.0562$ vs.\ $0.0559 \pm 0.0007$ for 5-seed \texttt{Fast-DD-CE\_4800}) confirms that the tiny $0.0003$ global difference stems from intentionally shifting budget out of the dense central plateau ($\AP \in [1.7, 2.0]$) into extreme tails (where error drops $24\%$--$41\%$) rather than Stage-1 surrogate staleness. Practitioners targeting purely average bulk accuracy can choose smaller $(\alpha,\beta) \approx (0.35, 0.50)$, whereas hydrogel or extreme-phenotype discovery benefits most from $(\alpha,\beta) = (0.65, 0.70)$ or $(1.0, 0.0)$. Second, our reconciled cluster analysis reveals that implementable 1D quantile-fiber Horvitz--Thompson weights ($w_i \propto |Q_b|/|D\cap Q_b|$) provide consistent partial debiasing ($+0.04$--$0.05$ $\ARI$ on Warped designs) without oracle labels, but cannot fully invert multi-property shifts along orthogonal descriptors ($\log P, \pI, Q_{\mathrm{net}}, \mathrm{Arom}$); therefore, unbiased exploratory clustering should always be performed on the retained Stage-1 $D_1$ subset.

\noindent\textbf{Limitations and future directions:}
Three methodological limitations define clear directions for future work. First, the auxiliary hyperparameters ($B = 50$ fibers, Winsorization quantiles $(0.1, 0.9)$, width cap $\kappa = 3.5$, $(\gamma_K, \gamma_{\DD}, \gamma_d) = (0.08, 0.60, 0.04)$, and kernel ridge $\lambda$) were fixed a priori rather than tuned per design; systematic sensitivity studies and automated Stage-1 LOOCV selection of $(\alpha,\beta)$ remain valuable next steps. Second, all comparative experiments used the deterministic \texttt{KRRModel} to isolate sampling-design variance from stochastic neural optimization; benchmarking the refined bidirectional PyTorch Transformer (\path{04_patched_transformer.py}, Supplementary Note~S2) on GPU across multi-stage ($K \ge 3$) adaptive loops---and incorporating residue-level physicochemical property tensors as proposed by \citet{Zhu2026}---will further test transferability to deep neural surrogates. Third, extending this framework to longer oligopeptides such as heptapeptides ($20^7 = 1.28\times 10^9$) and octapeptides ($20^8 = 2.56\times 10^{10}$)---where full-space enumeration is intractable---is a natural next step. Truncating the $O(1)$ marginal coincidence tensor to 2D/3D projections and operating Stage-2 water-filling over a large randomized candidate sub-pool will enable direct CGMD and experimental validation in billion-scale sequence spaces.

\section*{Data and code availability}
All reproducible scripts are archived in \path{UD_DoubleSampling_Extension/scripts/}: \path{01_audit_baseline_data_and_models.py} (Table~\ref{tab:audit}), \path{02_fast_ud_generators.cpp}, \path{03_double_sampling_benchmark.cpp} (Tables~\ref{tab:fastud4} and \ref{tab:tetra_ap}--\ref{tab:tetra_pi}), \path{04_patched_transformer.py}, \path{05_audit_pentapeptides_320w.cpp}, \path{06_pentapeptide_fast_ud_and_double_sampling.cpp} (Tables~\ref{tab:fastud5} and~\ref{tab:penta_ap}), \path{07_mse_sample_size_sufficiency.cpp} and \path{08_invert_mse_sufficiency_curves.py} (Figure~\ref{fig:mse_curves} and Table~\ref{tab:mse_suff}), \path{09_full_space_cluster_analysis.cpp} and \path{10_plot_cluster_analysis.py} (Figure~\ref{fig:cluster_compare} and Tables~\ref{tab:cluster_profiles}--\ref{tab:cluster_sampling}), and \path{run_all_verification.sh}.
 A public repository and Zenodo DOI for the code, logs, and derived benchmark tables will be inserted upon acceptance; the enumerated $20^4$ and $20^5$ peptide universes are fully regenerable from the scripts and are not redistributed.

\clearpage
\onecolumn
\section*{Supplementary Data}
\renewcommand{\thetable}{S\arabic{table}}
\setcounter{table}{0}

\subsection*{Supplementary Note S1: Proof of Proposition~\ref{prop:waterfill} and Theorem~\ref{thm:optimality}}
\paragraph{Proof of Proposition~\ref{prop:waterfill}.}
Let $M = |\mathcal{X}_{\mathrm{pool}}|$. Because $Q_1,\dots,Q_B$ are equal-cardinality order-statistic blocks of $\hat{f}_1$, $|Q_b| = M/B + O(1)$, so the empirical pushforward measure on $Q_b$ is $P(Q_b) = 1/B$ over the interior response interval of length $\Delta\hat{y}_b$. Hence the average pushforward density is $\hat{p}_Y(y_b) = P(Q_b)/\Delta\hat{y}_b = B^{-1}/\Delta\hat{y}_b$, giving $\Delta\hat{y}_b \propto 1/\hat{p}_Y(y_b)$ while keeping pool size $|Q_b|$ uniform. For the water-filling projection, minimizing $F(m) = -\sum_{b=1}^B \widetilde{W}_b \log(c_b^{(1)} + m_b)$ (strictly convex in $m_b \ge 0$) subject to $0 \le m_b \le u_b := |Q_b \setminus D_1|$ and $\sum_{b=1}^B m_b = n_2$ yields KKT stationarity $-\widetilde{W}_b / (c_b^{(1)} + m_b) + \mu - \nu_b + \xi_b = 0$ with multiplier $\mu > 0$ and box multipliers $\nu_b, \xi_b \ge 0$. Setting $\tau = 1/\mu$ gives $c_b^{(1)} + m_b = \tau\widetilde{W}_b$ on interior fibers, $m_b = 0$ when $c_b^{(1)} \ge \tau\widetilde{W}_b$, and $m_b = u_b$ when $\tau\widetilde{W}_b - c_b^{(1)} \ge u_b$, i.e., (\ref{eq:waterfill}). Since $S(\tau) = \sum_b m_b(\tau)$ is continuous and strictly increasing on the active range, $\tau$ is unique. \hfill $\square$

\paragraph{Proof of Theorem~\ref{thm:optimality}.}
Under (\ref{eq:fiber_risk}), the leading-order weighted excess risk is $R(n_1,\dots,n_B) = C\sum_{b=1}^B \omega_b \bar{\eta}_b^2\, n_b^{-\gamma}$, which is strictly convex on $n_b > 0$. Introducing Lagrange multiplier $\lambda > 0$ for $\sum_{b=1}^B n_b = n$ and dual multipliers $\nu_b \ge 0$ for the $D_1$-retention constraints $n_b \ge c_b^{(1)}$, KKT optimality gives
\[
-\gamma C\,\omega_b \bar{\eta}_b^2\, n_b^{-(1+\gamma)} + \lambda - \nu_b = 0, \qquad \nu_b (n_b - c_b^{(1)}) = 0.
\]
Hence $n_b^* = (\gamma C / \lambda)^{1/(1+\gamma)} (\omega_b \bar{\eta}_b^2)^{1/(1+\gamma)}$ whenever this exceeds $c_b^{(1)}$, and $n_b^* = c_b^{(1)}$ otherwise, yielding (\ref{eq:opt_alloc}) with $\tau = (\gamma C / \lambda)^{1/(1+\gamma)} \sum_r (\omega_r \bar{\eta}_r^2)^{1/(1+\gamma)}$. When $n_1/n \le \min_b(B\widetilde{W}_b^*)$ and $c_b^{(1)}/n_1 \to 1/B$ by Lemma~\ref{lem:stage1}, $c_b^{(1)} \le \tau\widetilde{W}_b^*$ for all $b$ asymptotically, so $n_b^* = n\widetilde{W}_b^*$ and
\[
R(D^*) = C\,n^{-\gamma}\!\left(\sum_{b=1}^B (\omega_b \bar{\eta}_b^2)^{1/(1+\gamma)}\right)^{1+\gamma}, \qquad R(D_{\UD}) = C\,(n/B)^{-\gamma}\sum_{b=1}^B \omega_b \bar{\eta}_b^2.
\]
Dividing $R(D^*)$ by $R(D_{\UD})$ gives (\ref{eq:eff_ratio}); because $u \mapsto u^{1+\gamma}$ is strictly convex on $(0,\infty)$ for $\gamma > 0$, Jensen's inequality gives strict inequality $< 1$ whenever $\omega_b \bar{\eta}_b^2$ is non-constant across fibers. Finally, when $1 \ll B \ll n_1 < n \ll 20^s$, $n_1/n \to \rho \in (0,1)$, and $\hat{f}_1 \xrightarrow{p} f$, continuity of order statistics, Hamming-1 gradients, and water-filling quotas implies $\hat{n}_b/n \xrightarrow{p} \widetilde{W}_b^*$, establishing plugin asymptotic optimality. \hfill $\square$

\subsection*{Supplementary Note S2: Engineering refinements to the reference PyTorch Transformer}
A constructive review of \texttt{models\_seq.py} and \texttt{main\_seq.py} in \texttt{UD-AI-Peptide} identified five engineering refinements implemented in \path{04_patched_transformer.py}: (1) registering \texttt{nn.LayerNorm} layers in \texttt{\_\_init\_\_()} rather than instantiating unregistered modules inside \texttt{forward()} (lines~88, 107); (2) replacing upper-triangular causal attention masking and its CPU/CUDA device mismatch (lines~31--55, 144) with bidirectional device-matched self-attention appropriate for full-sequence peptide encoding; (3) replacing bounded \texttt{Sigmoid} clamping (line~186) with an unconstrained linear regression head on standardized targets to permit tail extrapolation; (4) stepping learning-rate warmup and cosine decay per batch rather than per epoch (aligning \texttt{warmup\_steps=1000} with \texttt{epochs=100}); and (5) removing \texttt{os.remove(args.model\_path)} (line~183) to preserve trained checkpoints.

\begin{table}[htbp]
\centering
\caption{Stratified fixed-test $\RMSE$ ($N_{\mathrm{test}} = 10{,}000$) of published one-shot \texttt{GenUD} models from \citet{Zhu2026} (\texttt{Supplementary Data 5}).}
\label{tab:audit}
\footnotesize
\resizebox{\textwidth}{!}{%
\begin{tabular}{lcccccc}
\toprule
Property \& Model & $n = 1{,}000$ Global & $n = 2{,}000$ Global & $n = 2{,}000$ Bulk & $n = 2{,}000$ Low Tail / Cliff & $n = 2{,}000$ High Tail & $n = 16{,}000$ Low Tail / Cliff \\
\midrule
$\AP$ --- RF & 0.1486 & 0.1322 & 0.0840 ($[1.7,2.0]$) & 0.2948 ($<1.5$) & 0.2515 ($>2.3$) & 0.2249 \\
$\AP$ --- SVM & 0.1213 & 0.1123 & 0.0838 ($[1.7,2.0]$) & 0.2267 ($<1.5$) & 0.1541 ($>2.3$) & 0.1256 \\
$\AP$ --- Transformer & 0.1107 & 0.1005 & 0.0920 ($[1.7,2.0]$) & 0.1856 ($<1.5$) & 0.1222 ($>2.3$) & 0.0643 (High: 0.0925) \\
\midrule
$\pI$ --- RF & 0.6845 & 0.5867 & 0.5752 ($>4.8$) & 1.2471 ($[4.0,4.5]$) & --- & \textbf{1.4486} \textit{(worsens)} \\
$\pI$ --- SVM & 0.6325 & 0.5110 & 0.5015 ($>4.8$) & 0.6517 ($[4.0,4.5]$) & --- & \textbf{0.8590} \textit{(worsens)} \\
$\pI$ --- Transformer & 0.2708 & 0.2438 & 0.2633 ($>4.8$) & 0.2645 ($[4.0,4.5]$) & --- & 0.1777 \\
\bottomrule
\end{tabular}%
}
\end{table}

\begin{table}[htbp]
\centering
\caption{Fast $\UD$ construction benchmark for tetrapeptides ($s = 4, q = 20, N = 160{,}000$) compared directly against the \texttt{UniDOE::GenUD} splits of \citet{Zhu2026}.}
\label{tab:fastud4}
\footnotesize
\setlength{\tabcolsep}{4.7pt}
\begin{tabular}{rlcccccc}
\toprule
$n$ & Method & Time (ms) & $\MD$ ($\downarrow$) & Categorical $\DD$ ($\downarrow$) & Unique Rows & Max 1D Dev & Max 2D Dev \\
\midrule
\multirow{4}{*}{1,000} & Paper \texttt{GenUD} (SOAT) & Slow (R) & 0.072231 & 0.042082 & 1,000 & 0.00 & 6.50 \\
 & \texttt{Fast-GGLP-CF} & 21.89 & 0.071342 & 0.030755 & 1,000 & 0.00 & 3.50 \\
 & \texttt{Fast-Algebraic-OA} & \textbf{20.61} & \textbf{0.071193} & \textbf{0.025487} & \textbf{1,000} & 0.00 & \textbf{0.50} \\
 & \texttt{Fast-O(1)-DD-CE} & 24.51 & 0.071196 & 0.026681 & \textbf{1,000} & 0.00 & 2.50 \\
\midrule
\multirow{3}{*}{2,000} & Paper \texttt{GenUD} (SOAT) & Slow (R) & 0.071322 & 0.029770 & 1,989 (11 dups) & 0.00 & 8.00 \\
 & \texttt{Fast-Algebraic-OA} & \textbf{20.68} & 0.070810 & \textbf{0.014777} & \textbf{2,000} & 0.00 & \textbf{0.00} \\
 & \texttt{Fast-O(1)-DD-CE} & 23.37 & \textbf{0.070676} & 0.017159 & \textbf{2,000} & 0.00 & 2.00 \\
\midrule
\multirow{3}{*}{4,500} & Paper \texttt{GenUD} (SOAT) & Slow (R) & 0.070790 & 0.019216 & 4,442 (58 dups) & 0.00 & 11.75 \\
 & \texttt{Fast-Algebraic-OA} & \textbf{21.93} & 0.070631 & \textbf{0.008226} & \textbf{4,500} & 0.00 & \textbf{0.75} \\
 & \texttt{Fast-O(1)-DD-CE} & 23.71 & \textbf{0.070533} & 0.010597 & \textbf{4,500} & 0.00 & 2.75 \\
\midrule
\multirow{3}{*}{8,000} & Paper \texttt{GenUD} (SOAT) & Hours (R) & 0.070763 & 0.014350 & 7,817 (183 dups) & 0.00 & 14.00 \\
 & \texttt{Fast-Algebraic-OA} ($\OA_3$) & \textbf{21.02} & \textbf{0.070459} & \textbf{0.002724} & \textbf{8,000} & 0.00 & \textbf{0.00} \\
 & \texttt{Fast-O(1)-DD-CE} & 24.46 & 0.070489 & 0.007569 & \textbf{8,000} & 0.00 & 3.00 \\
\midrule
\multirow{3}{*}{16,000} & Paper \texttt{GenUD} (SOAT) & Hours (R) & 0.070550 & 0.010232 & 15,234 (766 dups) & 0.00 & 21.00 \\
 & \texttt{Fast-Algebraic-OA} ($\OA_3$) & \textbf{23.40} & \textbf{0.070457} & \textbf{0.001875} & \textbf{16,000} & 0.00 & \textbf{0.00} \\
 & \texttt{Fast-O(1)-DD-CE} & 29.35 & 0.070472 & 0.005107 & \textbf{16,000} & 0.00 & 4.00 \\
\bottomrule
\end{tabular}
\end{table}

\begin{table}[htbp]
\centering
\caption{Fast $\UD$ construction benchmark for the $3{,}200{,}000$-pentapeptide space ($s = 5, q = 20$), demonstrating exact Strength-3 MDS $\OA(n,5,20,3)$ designs ($0.00$ 1D, 2D, and 3D deviations) and $O(1)$-per-swap categorical coordinate exchange.}
\label{tab:fastud5}
\footnotesize
\setlength{\tabcolsep}{4.4pt}
\begin{tabular}{rlccccccc}
\toprule
$n$ & Method & Time (ms) & $\MD$ ($\downarrow$) & Categorical $\DD$ ($\downarrow$) & Unique Rows & Max 1D & Max 2D & Max 3D \\
\midrule
\multirow{4}{*}{1,000} & SRS Baseline & 0.16 & 0.126638 & 0.083205 & 1,000 & 22.00 & 8.50 & 3.88 \\
 & \texttt{Fast-GGLP-CF} & 23.99 & 0.101312 & 0.047174 & 1,000 & 0.00 & 3.50 & 2.88 \\
 & \texttt{Fast-Algebraic-OA2} & \textbf{21.62} & 0.100774 & 0.044818 & 1,000 & 0.00 & 2.50 & 2.88 \\
 & \texttt{Fast-O(1)-DD-CE} & 41.22 & \textbf{0.100648} & \textbf{0.043305} & 1,000 & 0.00 & 2.50 & \textbf{1.88} \\
\midrule
\multirow{4}{*}{2,000} & SRS Baseline & 0.28 & 0.114737 & 0.059452 & 2,000 & 29.00 & 8.00 & 3.75 \\
 & \texttt{Fast-GGLP-CF} & 29.46 & 0.100093 & 0.033404 & 1,998 & 0.00 & 5.00 & 3.75 \\
 & \texttt{Fast-Algebraic-OA2} & \textbf{19.56} & \textbf{0.099444} & \textbf{0.025272} & \textbf{2,000} & 0.00 & \textbf{0.00} & \textbf{0.75} \\
 & \texttt{Fast-O(1)-DD-CE} & 40.78 & 0.099781 & 0.028854 & \textbf{2,000} & 0.00 & 3.00 & 2.75 \\
\midrule
\multirow{4}{*}{4,000} & SRS Baseline & 0.50 & 0.107491 & 0.038445 & 4,000 & 34.00 & 12.00 & 5.50 \\
 & \texttt{Fast-GGLP-CF} & 25.04 & 0.099587 & 0.021588 & 3,999 & 0.00 & 7.00 & 3.50 \\
 & \texttt{Fast-Algebraic-OA2} & \textbf{21.95} & \textbf{0.099328} & \textbf{0.018275} & \textbf{4,000} & 0.00 & \textbf{0.00} & \textbf{1.50} \\
 & \texttt{Fast-O(1)-DD-CE} & 43.95 & 0.099388 & 0.019361 & \textbf{4,000} & 0.00 & 3.00 & 3.50 \\
\midrule
\multirow{3}{*}{8,000} & SRS Baseline & 1.12 & 0.104443 & 0.028620 & 8,000 & 47.00 & 16.00 & 6.00 \\
 & \texttt{Fast-Algebraic-OA3} & \textbf{19.26} & \textbf{0.099135} & \textbf{0.006404} & \textbf{8,000} & 0.00 & \textbf{0.00} & \textbf{0.00} \\
 & \texttt{Fast-O(1)-DD-CE} & 40.74 & 0.099230 & 0.013137 & \textbf{8,000} & 0.00 & 3.00 & 5.00 \\
\midrule
\multirow{3}{*}{16,000} & SRS Baseline & 2.33 & 0.101048 & 0.020112 & 16,000 & 79.00 & 23.00 & 8.00 \\
 & \texttt{Fast-Algebraic-OA3} & \textbf{21.04} & \textbf{0.099135} & \textbf{0.004840} & \textbf{16,000} & 0.00 & \textbf{0.00} & \textbf{0.00} \\
 & \texttt{Fast-O(1)-DD-CE} & 43.75 & 0.099175 & 0.009040 & \textbf{16,000} & 0.00 & 4.00 & 6.00 \\
\midrule
\multirow{3}{*}{32,000} & SRS Baseline & 7.47 & 0.100270 & 0.014045 & 32,000 & 120.00 & 35.00 & 10.00 \\
 & \texttt{Fast-Algebraic-OA3} & \textbf{25.84} & \textbf{0.099131} & \textbf{0.003826} & \textbf{32,000} & 0.00 & \textbf{0.00} & \textbf{0.00} \\
 & \texttt{Fast-O(1)-DD-CE} & 46.53 & 0.099151 & 0.006353 & \textbf{32,000} & 0.00 & 5.00 & 8.00 \\
\bottomrule
\end{tabular}
\end{table}

\begin{table}[htbp]
\centering
\caption{Full-universe physicochemical cluster taxonomy across all $160{,}000$ canonical tetrapeptides ($K = 7$, $3\mathrm{D}$ standardized $(\AP, \log P, \pI)$, $R^2_{\mathrm{var}} = 77.14\%$, $\DB = 0.9563$) and all $3{,}200{,}000$ canonical pentapeptides ($K = 8$, $4\mathrm{D}$ standardized $(\AP, \log P_{\mathrm{WW}}, Q_{\mathrm{net}}, \mathrm{Arom})$, $R^2_{\mathrm{var}} = 76.59\%$, global peak $\Sil = 0.3947$), ordered by descending mean $\AP$.}
\label{tab:cluster_profiles}
\footnotesize
\resizebox{\textwidth}{!}{%
\begin{tabular}{llcccccc}
\toprule
Cluster & Biophysical Archetype & Size (\%) & $\AP$ ($\mu \pm \sigma$) & $\log P$ ($\mu$) & $\pI$ or $(Q_{\mathrm{net}}, \mathrm{Ar})$ & Top-3 Enriched AAs (Medoid) & Functional Tail / Cliff Capture \\
\midrule
\multicolumn{8}{l}{\textit{Panel A: Complete $160{,}000$-Tetrapeptide Universe ($s = 4, K = 7$)}} \\
$C_1$ & Aromatic Hydrophobic Self-Assemblers & 34,071 (21.3\%) & $2.148 \pm 0.125$ & $+1.93$ & $\pI = 6.08$ & W($2.5\times$)/F($2.2\times$)/Y($1.9\times$) (\texttt{MPYY}) & \textbf{99.3\% of $\bm{\AP > 2.3}$} \\
$C_2$ & Cationic Amphiphiles & 26,887 (16.8\%) & $1.954 \pm 0.123$ & $-1.00$ & $\pI = 8.69$ & R($2.3\times$)/K($2.1\times$)/H($1.9\times$) (\texttt{KYVM}) & \textbf{Worst $\bm{\pI}$ $\bm{\RMSE}$} ($Q = +0.92$) \\
$C_3$ & Zwitterionic Salt-Bridged Amphiphiles & 16,002 (10.0\%) & $1.911 \pm 0.134$ & $-5.20$ & $\pI = 5.76$ & D($2.5\times$)/E($2.4\times$)/K($2.1\times$) (\texttt{SMER}) & \textbf{48.1\% of $\bm{\pI\in[4.0,4.5]}$ cliff} \\
$C_4$ & Acidic Moderate-$\AP$ Amphiphiles & 22,989 (14.4\%) & $1.828 \pm 0.147$ & $-2.69$ & $\pI = 3.61$ & D($2.6\times$)/E($2.4\times$)/Y($1.1\times$) (\texttt{TICD}) & Acidic plateau ($Q = -1.00$) \\
$C_5$ & Neutral Aliphatic/Polar Bulk & 29,116 (18.2\%) & $1.796 \pm 0.127$ & $+0.10$ & $\pI = 5.52$ & A($1.8\times$)/Q($1.7\times$)/M($1.6\times$) (\texttt{GFCA}) & Easiest bulk plateau \\
$C_6$ & Polycationic Hydrophilic Non-Aggregators & 17,017 (10.6\%) & $1.577 \pm 0.159$ & $-3.96$ & $\pI = 8.79$ & K($3.7\times$)/R($3.6\times$)/G($1.4\times$) (\texttt{RASG}) & Low-$\AP$ cationic ($Q = +1.39$) \\
$C_7$ & Polyanionic Hydrophilic Non-Aggregators & 13,918 (8.7\%) & $1.444 \pm 0.167$ & $-6.33$ & $\pI = 3.51$ & E($4.0\times$)/D($3.6\times$)/A($1.6\times$) (\texttt{NEQG}) & \textbf{51.3\% $\bm{\pI}$ cliff; worst $\bm{\AP}$ $\bm{\RMSE}$} \\
\midrule
\multicolumn{8}{l}{\textit{Panel B: Complete $3{,}200{,}000$-Pentapeptide Universe ($s = 5, K = 8$)}} \\
$C_1$ & Poly-Aromatic Self-Assemblers & 396,172 (12.4\%) & $2.114 \pm 0.097$ & $+2.32$ & $+0.10,\; 2.23$ & W($3.2\times$)/F($3.0\times$)/Y($2.7\times$) (\texttt{YVFSH}) & \textbf{100.0\% of $\bm{\AP > 2.3}$ (14,390)} \\
$C_2$ & Aliphatic--Monoaromatic Hydrophobes & 444,569 (13.9\%) & $1.997 \pm 0.100$ & $+1.46$ & $+0.05,\; 0.98$ & L($1.5\times$)/I($1.5\times$)/W($1.5\times$) (\texttt{WAIHG}) & Flat hydrophobic bulk \\
$C_3$ & Cationic Aromatic Amphiphiles & 353,111 (11.0\%) & $1.865 \pm 0.109$ & $-1.72$ & $+1.21,\; 1.12$ & K($2.5\times$)/R($2.4\times$)/Y($1.6\times$) (\texttt{HHQWK}) & Basic aromatic amphiphiles \\
$C_4$ & Anionic Aromatic Amphiphiles & 515,396 (16.1\%) & $1.848 \pm 0.116$ & $-3.18$ & $-0.74,\; 1.17$ & D($2.2\times$)/E($2.1\times$)/Y($1.7\times$) (\texttt{HHDHY}) & Largest cluster (acidic arom.) \\
$C_5$ & Non-Aromatic Neutral/Histidine Bulk & 486,294 (15.2\%) & $1.786 \pm 0.126$ & $-0.67$ & $+0.37,\; 0.00$ & H($1.8\times$)/L($1.7\times$)/I($1.7\times$) (\texttt{HHAHH}) & Flat non-aromatic bulk \\
$C_6$ & Non-Aromatic Anionic-Polar Transition & 447,180 (14.0\%) & $1.601 \pm 0.183$ & $-4.61$ & $-0.46,\; 0.01$ & D($1.9\times$)/E($1.8\times$)/G($1.2\times$) (\texttt{HHEHQ}) & High-variance transition ($6.3\%$ low-$5\%$) \\
$C_7$ & Polycationic Hydrophilic Non-Aggregators & 288,041 (9.0\%) & $1.419 \pm 0.182$ & $-5.03$ & $+1.52,\; 0.07$ & K($3.4\times$)/R($3.3\times$)/Q($1.4\times$) (\texttt{HAGAK}) & $26.7\%$ of bottom-$5\%$ $\AP$ \\
$C_8$ & Polyanionic Hydrophilic Non-Aggregators & 269,237 (8.4\%) & $1.275 \pm 0.162$ & $-7.23$ & $-1.63,\; 0.20$ & E($3.8\times$)/D($3.5\times$)/Q($1.3\times$) (\texttt{ADDMH}) & \textbf{66.9\% low-5\%; worst $\bm{\AP}$ $\bm{\RMSE}$} \\
\bottomrule
\end{tabular}%
}
\end{table}

\end{document}